\documentclass[10pt,twocolumn,letterpaper]{article}
\usepackage[table,dvipsnames]{xcolor}
\usepackage[pagenumbers]{cvpr}
\usepackage{microtype}
\usepackage{placeins}
\usepackage{multirow}
\usepackage{booktabs}
\usepackage{tabularx}
\usepackage{makecell}
\ifnum\pdfoutput<1
  \newenvironment{poseprompt}{\begin{quote}}{\end{quote}}
\else
  \usepackage{tcolorbox}
  \tcbuselibrary{skins,breakable}
  \newtcolorbox{poseprompt}{colback=gray!5,colframe=gray!40,boxrule=0.35pt,breakable,enhanced}
\fi
\usepackage{stfloats}
\definecolor{cvprblue}{rgb}{0.21,0.49,0.74}
\usepackage[breaklinks,colorlinks,allcolors=cvprblue]{hyperref}
\title{PoseCue: Beyond the Snapshot with Intent-Grounded Human Pose Editing}
\newcommand{\projectpage}{Project: \url{https://coltishall.github.io/posecue_web/}}
\author{%
Shichen Huang$^{1,2}$ \quad
Renlong Wu$^{1,2}$ \quad
Bobin Liu$^{1,2}$ \quad
Hanming Yin$^{1,2}$ \quad
Shenghao Lin$^{3}$ \\
Qi Du$^{3}$ \quad
Libo Hao$^{3}$ \quad
Hongzhi Zhang$^{1,2}$ \quad
Wangmeng Zuo$^{1,2}$\footnotemark[1] \\[4pt]
{\small $^{1}$Harbin Institute of Technology\qquad $^{2}$Pazhou Lab (Huangpu)} \\
{\small $^{3}$China Mobile Communications Company Limited Research Institute}
}
\ifnum\pdfoutput>0
  \makeatletter
  \g@addto@macro\@author{\\{\small\strut\projectpage} }
  \makeatother
  \newcommand{\pairwiserow}{\rowcolor{gray!10}[0pt][0pt]}
\else
  \newcommand{\pairwiserow}{\rowcolor{gray!10}}
\fi
\begin{document}
\twocolumn[{%
\renewcommand\twocolumn[1][]{#1}%
\maketitle
\ifnum\pdfoutput<1
  \begin{center}\projectpage\end{center}
  \begin{figure*}[t]
  \centering
\else
\vspace{-29pt}
\begin{minipage}{\textwidth}
\centering
\captionsetup{type=figure,skip=1pt}
\fi
\includegraphics[width=0.90\linewidth]{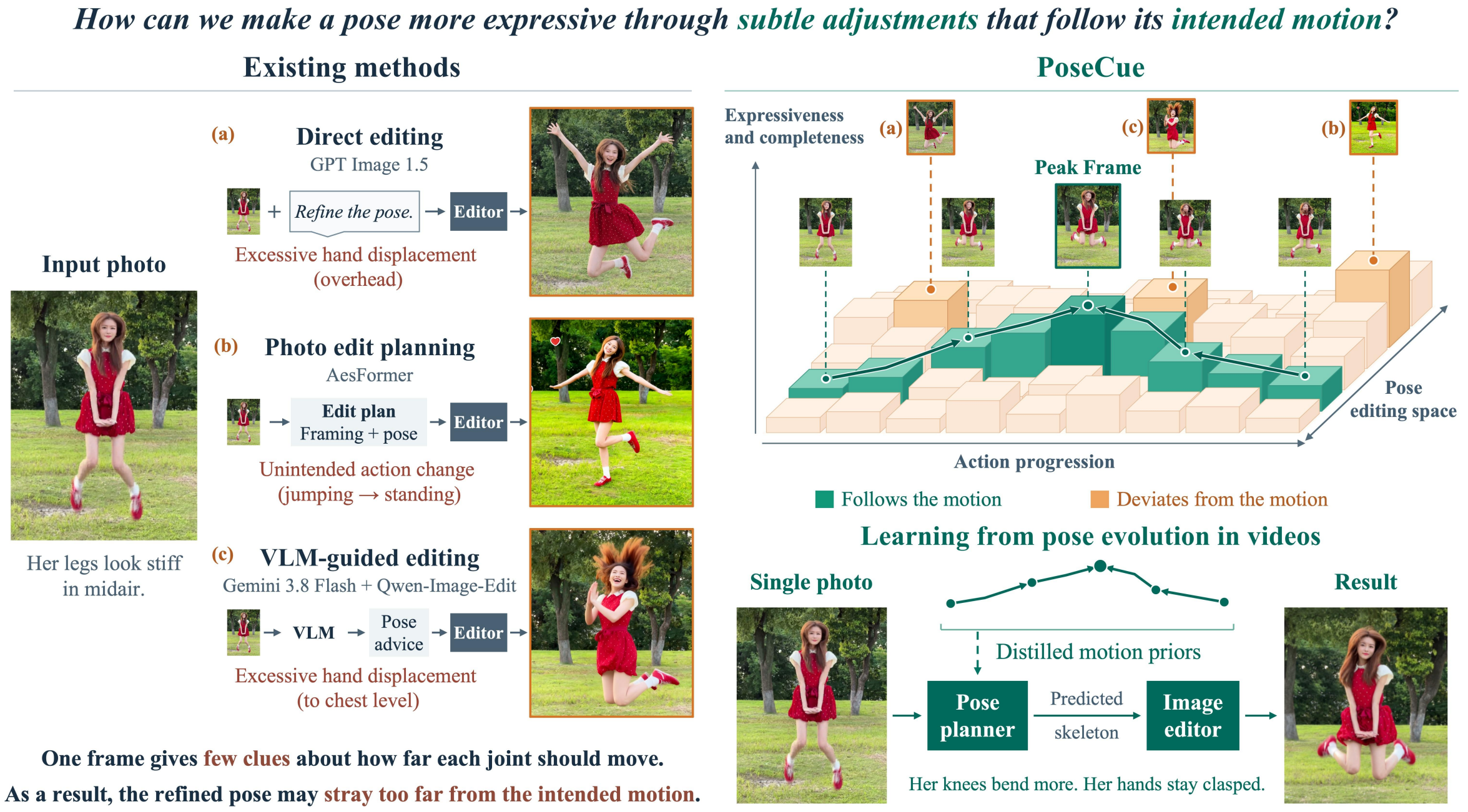}%
\caption{%
\ifnum\pdfoutput<1 Motivation and overview of PoseCue.\else\textbf{Motivation and overview of PoseCue.}\fi\space
A single photograph provides limited cues about which joints to adjust and by how much.
Existing methods may introduce excessive joint displacement (a, c) or even alter the intended action (b).
PoseCue distills pose-evolution priors from videos to guide targeted pose refinement from a single image.
The resulting pose is more expressive while remaining consistent with the intended motion.
}
\label{fig:intro}
\ifnum\pdfoutput<1
  \end{figure*}
\else
  \end{minipage}
  \par\smallskip
\fi
}]
\begingroup
\renewcommand{\thefootnote}{\fnsymbol{footnote}}
\footnotetext[1]{Corresponding author.}
\endgroup
\begin{abstract}
Portrait photographs may capture incomplete or awkward poses that do not fully express the intended action, yet existing methods offer limited support for autonomously identifying and correcting such deficiencies.
We introduce Autonomous Pose Improvement (API) to enhance pose expressiveness after capture while preserving the intended action, subject identity, and scene content.
By automating pose analysis and refinement, API allows users to improve a single photograph without providing editing instructions, region annotations, or target poses.
Specifically, we propose PoseCue, which decouples autonomous pose planning from image editing through explicit skeleton conditioning.
Its coarse-to-fine planner coordinates global posture and local joint adjustments.
To mitigate the ambiguity caused by missing temporal context, PoseCue distills spatiotemporal pose-evolution priors from real-world action sequences into a single-image predictor and then integrates the predicted priors into the planner through stage-wise injection.
We further establish the API benchmark from real-world videos by forming temporally ordered refinement groups that pair frames requiring refinement with peak frames depicting more complete and natural poses of the same intended action, supporting the learning of pose evolution.
Extensive experiments demonstrate that PoseCue outperforms state-of-the-art methods in pose improvement and intent preservation.
The code, benchmark, and pretrained models will be publicly released.
\end{abstract}

\setlength{\parfillskip}{0pt plus .70\columnwidth}
\finalhyphendemerits=1000000\relax
\section{Introduction}
Portrait photography captures a snapshot of a person, recording their appearance and conveying emotion through body pose~\cite{kosti2017emotion}.
However, physical limitations, imperfect coordination, or mistimed capture can produce underextended limbs or awkward poses that do not fully express the intended action~\cite{lou2021aesthetic,jiang2023photohelper,du2026aesformer}.
Users seek to improve poses in existing photographs while preserving the intended action.

Existing efforts to improve portrait photographs broadly fall into guidance during capture~\citep{li2025spas,you2026photoframer,li2026shuttermuse,laiti2026memcoach,liu2023beyond} and optimization after capture~\citep{du2026venus,du2026aesformer,yao2026photoagent}.
At capture time, photography assistants provide guidance on framing and camera viewpoints~\citep{li2025spas,you2026photoframer,liu2023beyond}, recommend scene-appropriate poses~\citep{li2026shuttermuse}, or offer actionable feedback to improve image memorability~\citep{laiti2026memcoach}.
After capture, methods refine composition through aesthetic cropping~\citep{du2026venus} or autonomously plan and execute edits to composition, lighting, subject pose, and scene content~\citep{du2026aesformer,yao2026photoagent}.
However, these approaches primarily target photographic aesthetics or memorability, with limited emphasis on how fully the current pose expresses the subject's intended action.
Autonomously identifying pose deficiencies and making targeted corrections while preserving that intent therefore remains insufficiently explored.

In this work, we introduce Autonomous Pose Improvement (API), a task that enhances pose expressiveness from a single photograph while preserving action intent, subject identity, and scene content without requiring additional user guidance.
In Fig.~\ref{fig:intro}, bending the knees further makes the jump more expressive while preserving the clasped-hand gesture.
Raising the hands alters this gesture, while a more drastic edit turns the jump into a standing pose.
Realizing this goal poses three key challenges:
(1) Ambiguity in pose improvement. A single snapshot provides limited evidence about which joints should move, in what direction, and by how much to better express the intended action.
Even plausible adjustments to individual joints may disrupt the original gesture or alter the action itself.
(2) Coordination across pose scales. Global body posture and local joint configurations are interdependent, requiring adjustments that balance overall coordination with local precision.
(3) Coupled pose planning and editing. Jointly determining pose adjustments and executing the edit makes it difficult to control structural changes while preserving subject appearance.

We propose PoseCue, a framework that decouples autonomous pose planning from image editing by using the predicted skeleton as explicit conditioning.
Specifically, we design a coarse-to-fine pose refinement network that first establishes the overall body configuration and then uses it to guide local joint adjustments.
Real-world videos reveal how individual joints move in coordination as an action unfolds.
Frames depicting the same action at different levels of pose completeness offer cues about which adjustments can enhance expressiveness while preserving intent.
We train a spatiotemporal encoder to learn semantically consistent pose-evolution priors from these sequences.
We distill these priors into a single-image predictor and inject its predictions into the planner at each refinement stage.
Moreover, a task-adapted image editor follows the predicted skeleton to realize the planned pose changes while preserving subject identity and scene content.

To support model training and evaluation, we construct an API benchmark from real-world videos by using more complete poses within an action sequence to supervise the improvement of less complete ones.
A VLM-based automated pipeline identifies groups of frames depicting the same intended action and selects a \emph{peak frame} with high pose completeness and naturalness as the target.
We pair this target with source frames requiring refinement, retaining the temporal order of frames within each group.
Extensive comparisons on the benchmark show that PoseCue achieves the highest pose improvement and intent preservation scores.
Qualitative results further demonstrate that PoseCue produces more expressive poses while preserving the intended action, subject identity, and scene content.

Our contributions can be summarized as:
\begin{itemize}
\item We introduce the Autonomous Pose Improvement (API) task, which aims to autonomously correct pose deficiencies from a single photograph, enabling fuller expression of the original action while preserving its intent.
\item We establish the API benchmark from real-world videos, organized into refinement groups that preserve temporal order and action semantics.
\item We propose PoseCue, which guides coarse-to-fine pose planning through stage-wise injection of spatiotemporal pose-evolution priors distilled from motion sequences.
\item Extensive quantitative and qualitative evaluations demonstrate that PoseCue outperforms state-of-the-art methods in pose improvement and intent preservation.

\end{itemize}

\begin{figure*}[t]
    \centering
    \includegraphics[width=0.95\textwidth]{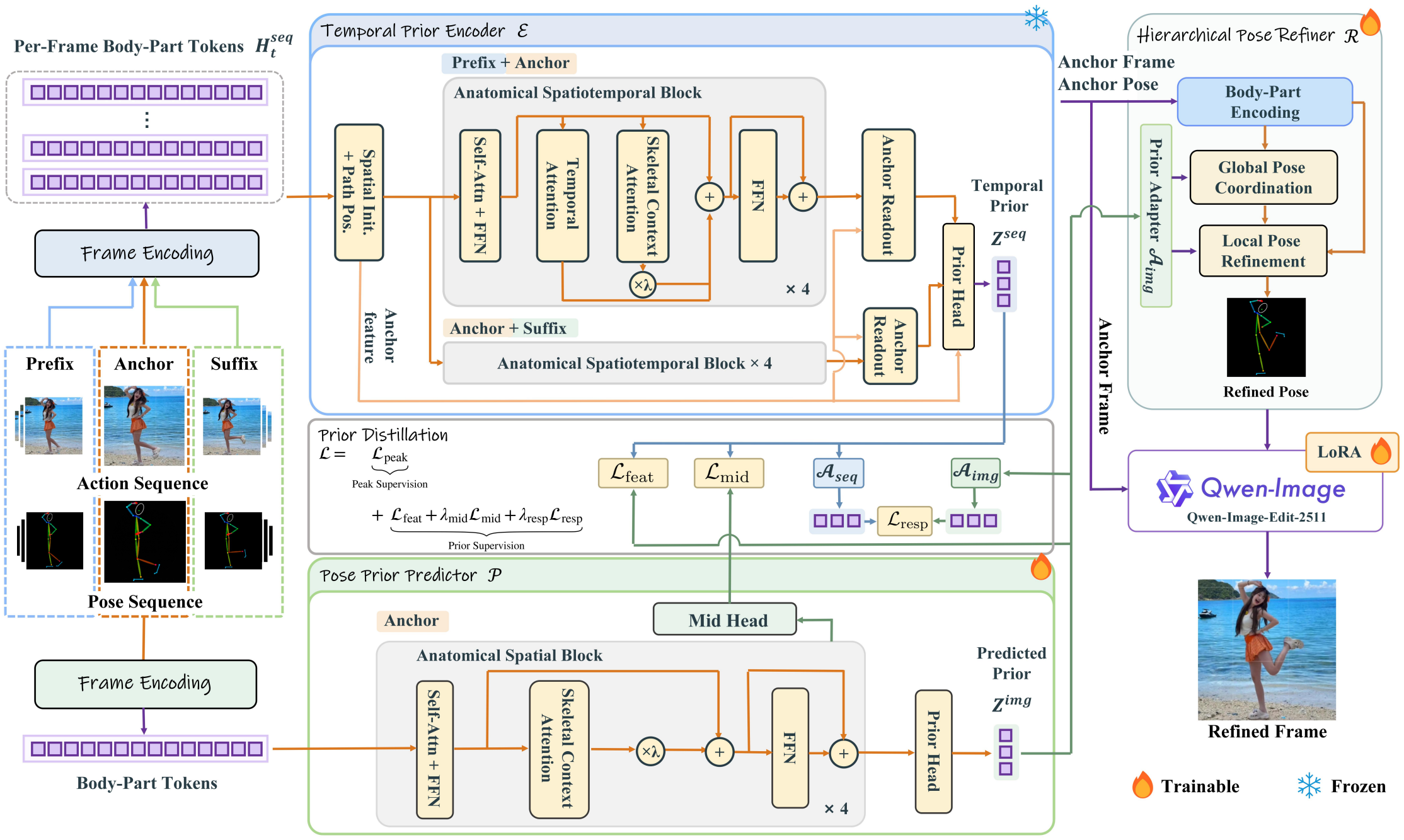}
    \vspace{-1em}
    \caption{Overview of PoseCue. Given a portrait and its keypoints, $\mathcal P$ predicts pose evolution priors, which $\mathcal{A}_{img}$ injects into $\mathcal R$ to progressively refine the body and hands. During training, $\mathcal E$ extracts priors from multi-frame observations sharing a peak reference and supervises $\mathcal P$. The refined pose then guides a LoRA-adapted Qwen-Image-Edit-2511~\cite{qwen2025imageedit2511} to improve pose completeness.}
    \label{fig:pipeline}
    \vspace{-0.5em}
\end{figure*}
\section{Related Work}
\noindent\textbf{Photographic Guidance.}
Photographic guidance assists users in choosing framing, viewpoints, and subject poses before or during capture.
Existing methods guide composition through camera adjustments or instructions with visual exemplars~\citep{li2025spas,you2026photoframer}.
Others combine composition guidance with scene-conditioned pose recommendations~\citep{li2026shuttermuse} or jointly plan subject pose, camera configuration, and lighting in 3D scenes~\citep{jiang2026before}.
Actionable natural-language feedback also helps users capture more memorable photographs~\citep{laiti2026memcoach}.
These approaches primarily guide photographic decisions according to scene context, aesthetics, or memorability.
PoseCue focuses on improving the captured pose, using the depicted action to guide targeted refinements that preserve its original intent.

\noindent\textbf{Aesthetic Photo Enhancement.}
Photo enhancement improves appearance, composition, and scene structure after capture.
Early learning-based methods predict tonal adjustments or retouching sequences~\citep{bychkovsky2011learning,hu2018exposure}, while language-based planners select retouching operations and parameters~\citep{dutt2025monetgpt,lin2025jarvisart,chen2026photoartagent}.
Image cropping further improves composition~\citep{yan2013learning,wei2018goodview,zeng2019reliable,wang2017deepcropping,li2018a2rl,du2026venus}.
AesFormer~\citep{du2026aesformer} separates aesthetic planning from generative editing to adjust composition, viewpoint, and pose, while PhotoAgent~\citep{yao2026photoagent} uses planning and visual feedback for iterative aesthetic editing.
These broader aesthetic objectives do not explicitly assess how fully a pose expresses the original action.
\mbox{PoseCue} targets intent-preserving pose improvement through explicit skeletal planning that coordinates global posture and local~joint~adjustments.

\noindent\textbf{Image Editing Models.}
Generative image editing supports textual and spatial control.
Text-guided methods edit images through prompt changes~\citep{hertz2023prompttoprompt} or natural-language instructions~\citep{brooks2023instructpix2pix}, while multimodal models support text and image conditioning~\citep{bfl2025kontext,wu2025qwenimage,wu2025omnigen2,deng2025bagel}.
Spatial control introduces conditions such as human skeletons into diffusion models~\citep{zhang2023controlnet,mou2024t2iadapter}, while pose-conditioned synthesis combines source appearance with prescribed target poses~\citep{ma2017pg2,li2024unihuman,siarohin2018deformable,albahar2021posewithstyle,bhunia2023person}.
These methods primarily execute supplied editing conditions.
PoseCue instead determines a refinement direction from the depicted action, using pose-evolution priors learned from action sequences to guide explicit skeletal planning.

\section{Methods}

Given a single portrait $I_a$, PoseCue autonomously improves pose completeness and expressiveness while preserving the intended action.
As illustrated in Fig.~\ref{fig:pipeline}, it decouples pose planning from image editing through an explicit skeleton.
The planner takes normalized keypoints $P_a\in\mathbb R^{67\times2}$ and confidence scores $C_a$, together with the input image, and predicts an improved pose $\widehat P$.
First, to coordinate adjustments across pose scales, a hierarchical refiner establishes the global body configuration before refining hand placement, orientation, and articulation (Sec.~\ref{sec:posecue_planning}).
Second, because a single frame provides limited temporal context for determining the improvement direction, we learn pose-evolution priors from real-world action sequences (Sec.~\ref{sec:posecue_priors}).
A single-image predictor estimates these priors at inference, and a state-adaptive adapter injects them into the refinement process (Sec.~\ref{sec:posecue_guidance}).
The predicted skeleton then conditions a task-adapted image editor to realize the planned changes.

\subsection{Hierarchical Pose Refinement}
\label{sec:posecue_planning}
Body refinement requires global coordination of the torso and limbs, while hand refinement requires precise control of hand orientation and finger articulation to express gestures such as pointing or grasping.
Our hierarchical refiner $\mathcal R$ therefore follows a coarse-to-fine process, first coordinating the body globally and then refining the hands locally.
Given $I_a$, $P_a$, and $C_a$, $\mathcal R$ combines visual evidence with geometry, confidence, and keypoint identity to construct per-keypoint features.
These features support global body coordination while retaining individual finger information for subsequent hand refinement.

\noindent\textbf{Global Pose Coordination.}
To model whole-body relationships, we aggregate each hand's finger features into one whole-hand token.
Together with the 27 body tokens, they form $H_a^{\mathrm{body}}\in\mathbb R^{29\times d_R}$, where $d_R$ is the body feature dimension.
Keypoint-aware attention exchanges information across these tokens while accounting for anatomical relationships, \ie,
\begin{equation}
a_{bc}
=\operatorname{softmax}_{c}
\left(
\frac{q_b^\top k_c+q_b^\top r_{bc}}{\sqrt{d_h}}
\right),
\end{equation}
where $q_b,k_c\in\mathbb R^{d_h}$ are queries and keys, and $d_h$ is the attention-head dimension.
The relation embedding $r_{bc}$ encodes ordered token identities and skeletal relationships, including connectivity and bilateral symmetry.
From the interacting features, $\mathcal R$ predicts an initial displacement for each joint.
To coordinate these predictions along a limb and avoid unnatural local configurations, we adjust each child joint's displacement according to its parent's update, \ie,
\begin{equation}
d_v=d_v^0+\alpha_{u\to v}m_{u\to v},
\end{equation}
where $d_v^0$ is the initial prediction for child joint $v$, $m_{u\to v}$ is a correction, and $\alpha_{u\to v}$ controls its contribution.
The correction and gate depend on parent--child features, the parent's displacement proposal, and local geometry.
Updated features and corrected proposals propagate along the limb from parent to child.
We then limit the displacement magnitudes and update the body keypoints to obtain $P^B$.

\noindent\textbf{Local Pose Refinement.}
We update the original hand-keypoint positions using the wrist positions in $P^B$ to form candidate positions.
Visual features sampled at the original and candidate positions capture the current hand appearance and the surrounding scene at its potential placement.
We first adjust each hand as a whole: translation determines its placement, and rotation is then predicted from the translated state.
We subsequently refine individual finger joints using local visual and geometric evidence.
As in body coordination, finger updates propagate from root to tip so that each joint accounts for preceding adjustments along the finger.
The refined hands and remaining body keypoints together form the final pose $\widehat P$.
The prior guidance used throughout this process is introduced in Sec.~\ref{sec:posecue_guidance}.

\subsection{Learning Pose-Evolution Priors}
\label{sec:posecue_priors}
We construct observation paths for the temporal encoder $\mathcal E$ from source frames sharing a peak reference.
Each path contains frames from one temporal side of the peak: earlier frames follow chronological order, while later frames are reversed, orienting all paths toward the peak.
Taking the current frame as the anchor, we split each path into two overlapping subpaths.
Relative to the anchor, the $-$ and $+$ subpaths contain observations farther from and closer to the peak, respectively, with both including the anchor.

\noindent\textbf{Spatiotemporal Encoding.}
For each observation, body-part queries gather global visual features describing the action and scene, together with local features describing part appearance and nearby details.
A learned fusion then combines these responses with the queries.
The resulting 27 body tokens and two whole-hand tokens form $H_t^{\mathrm{seq}}\in\mathbb R^{29\times d_E}$, where $d_E$ is the encoder feature dimension.
After an initial within-frame interaction, we add positional embeddings to the tokens to encode path positions and then process each subpath with four spatiotemporal encoding blocks.
Each block first exchanges information among body parts within a frame to establish whole-body context, then models both the evolution of individual parts and the coordinated changes of connected parts through two parallel attention branches.
For the normalized feature $x_{t,b}$ of part $b$ at path position $t$ after within-frame interaction, these branches compute as,
\begin{equation}
\begin{aligned}
o^{\mathrm{temp}}_{t,b}
&=\operatorname{Attn}_{\mathrm{temp}}
\left(x_{t,b},\{x_{\tau,b}\}_{\tau\in\mathcal T}\right),\\
o^{\mathrm{skel}}_{t,b}
&=\operatorname{Attn}_{\mathrm{skel}}
\left(x_{t,b},\{x_{\tau,c}\}_{\tau\in\mathcal T,\;c\in\mathcal N(b)}\right),
\end{aligned}
\end{equation}
where $\mathcal T$ contains valid subpath positions and $\mathcal N(b)$ denotes direct skeletal neighbors.
The first branch follows the same part across observations; the second reads its connected parts across observations, providing anatomical context for interpreting its changes.
Each attention operator takes a query followed by keys and values.
The projected responses are added residually to the input features, with a learned coefficient scaling the skeletal response, followed by a feed-forward residual update.

\noindent\textbf{Anchor Prior Readout.}
To extract guidance relevant to the current pose, we use the anchor feature $h^0_{a,b}$, obtained before temporal interaction, to query the encoded same-part features $H_b^\pm$.
The resulting summaries are combined with the anchor state to produce its evolution prior, \ie,
\begin{equation}
\begin{aligned}
g_b^\pm
&=\operatorname{Attn}_{\pm}(h^0_{a,b},H_b^\pm),\\
z_b^{\mathrm{seq}}
&=\operatorname{Head}_{\mathrm{seq}}
\left([h^0_{a,b};g_b^-;g_b^+]\right),
\end{aligned}
\end{equation}
where brackets denote concatenation.
Stacking these outputs yields
$Z^{\mathrm{seq}}\in\mathbb R^{29\times d_z}$,
with one $d_z$-dimensional prior feature for each body-part token.
The optimization of the pose-evolution prior is described in Sec.~\ref{sec:posecue_training}.
\subsection{Prior-Guided Hierarchical Pose Refinement}
\label{sec:posecue_guidance}
The temporal encoder $\mathcal E$ provides guidance from multiple observations during training, while pose improvement at inference relies on a single image.
We introduce a predictor $\mathcal P$ to estimate pose-evolution priors from the input frame and an adapter $\mathcal A_{\mathrm{img}}$ to inject them into the hierarchical refiner.

\noindent\textbf{Single-Image Prior Prediction.}
The predictor $\mathcal P$ uses spatial interaction structures corresponding to those of $\mathcal E$.
Each block retains within-frame whole-body interaction, direct skeletal-neighbor attention, and learned scaling of the neighbor residual.
These operations use the current pose and its spatial relationships to predict evolution cues.
We initialize compatible parameters in the visual reader, spatial and skeletal attention modules, and final prior projection from $\mathcal E$, transferring representations learned from action sequences.
Four spatial blocks process the current-frame tokens, and a prior head maps the final representations to
$Z^{\mathrm{img}}=\mathcal P(I_a,P_a,C_a)$.

\noindent\textbf{State-Adaptive Prior Injection.}
The relevant prior cues change as refinement progresses from body coordination to hand placement and orientation.
The Prior Adapter $\mathcal A_{\mathrm{img}}$ therefore conditions prior injection on the current refinement state.
We denote the injection stages by $\mathcal S_{\mathrm{inj}}$, comprising body coordination and the translation and rotation steps within hand refinement.
At each stage $s\in\mathcal S_{\mathrm{inj}}$, it updates the feature state $h^s$ using the predicted prior $Z^{\mathrm{img}}$, \ie,
\begin{equation}
\delta^s=\mathcal A_{\mathrm{img}}^s(h^s,Z^{\mathrm{img}}),
\quad
h^{s,+}=h^s+\delta^s,
\end{equation}
where $h^{s,+}$ denotes the updated feature state.
Body features receive corresponding part priors after the initial interaction blocks, while hand translation and rotation select priors through state-conditioned cross-attention.
For finger refinement, the same-side upper-limb and whole-hand priors guide the aggregation of the remaining valid prior tokens into shared hand context, complementing local visual and geometric features used to refine individual finger joints.
During training, a corresponding adapter $\mathcal A_{\mathrm{seq}}$ injects the temporal prior $Z^{\mathrm{seq}}$.
We supervise the single-image predictor through both prior representation alignment and injection response alignment, transferring the temporal guidance and its effects on pose refinement.
The training procedure and objectives are detailed below.

\subsection{Training and Inference}
\label{sec:posecue_training}
We first pretrain $\mathcal R$ using peak-frame supervision with prior injection disabled.
We then train $\mathcal E$ and $\mathcal A_{\mathrm{seq}}$ with $\mathcal R$ fixed, followed by joint fine-tuning of these components.
Both phases use peak-frame supervision of the refined poses and auxiliary masked pose reconstruction of non-anchor observations.
Finally, we freeze $\mathcal E$ and $\mathcal A_{\mathrm{seq}}$ and train $\mathcal P$ and $\mathcal A_{\mathrm{img}}$, initially keeping $\mathcal R$ fixed and subsequently fine-tuning it jointly with the single-image modules.
The following objectives apply to this single-image learning stage.
\noindent\textbf{Peak Supervision.}
Peak-frame keypoints supervise intermediate outputs throughout hierarchical refinement, as well as the final pose.
Let $\mathcal S_{\mathrm{pose}}$ denote the set of supervised outputs.
For each $r\in\mathcal S_{\mathrm{pose}}$, $\mathcal L_r$ measures the bounding-box-normalized Euclidean error over valid keypoints.
With output weights $\beta_r$, the pose supervision loss is,
\begin{equation}
\mathcal L_{\mathrm{peak}}
=\sum_{r\in\mathcal S_{\mathrm{pose}}}\beta_r\mathcal L_r.
\end{equation}
\noindent\textbf{Prior Supervision.}
Let $\mathcal D_M$ denote the masked mean Smooth L1 loss~\cite{girshick2015fast} and $\operatorname{sg}$ denote stop-gradient.
We first align the predicted prior with the temporal prior, \ie
\begin{equation}
\mathcal L_{\mathrm{feat}}
=\mathcal D_M
\left(
Z^{\mathrm{img}},
\operatorname{sg}(Z^{\mathrm{seq}})
\right).
\end{equation}
To guide intermediate representations, we supervise an intermediate prior readout $Z_{\mathrm{mid}}^{\mathrm{img}}$ using the same temporal target, which can be written as,
\begin{equation}
\mathcal L_{\mathrm{mid}}
=\mathcal D_M
\left(
Z_{\mathrm{mid}}^{\mathrm{img}},
\operatorname{sg}(Z^{\mathrm{seq}})
\right).
\end{equation}
Representation alignment alone does not directly constrain how the priors affect refinement features.
We therefore align the adapters' residuals to encourage similar feature updates under the same refinement state.
At each injection stage $s\in\mathcal S_{\mathrm{inj}}$, the two adapters receive the same detached refinement state, shared validity masks, and their respective priors $Z^{\mathrm{img}}$ from $\mathcal P$ and $Z^{\mathrm{seq}}$ from $\mathcal E$, producing residuals $\delta_{\mathrm{img}}^s$ and $\delta_{\mathrm{seq}}^s$.
The response alignment loss can be written as,
\begin{equation}
\mathcal L_{\mathrm{resp}}
=\sum_{s\in\mathcal S_{\mathrm{inj}}}\omega_s
\mathcal D_{M_s}
\left(
\delta_{\mathrm{img}}^s,
\operatorname{sg}(\delta_{\mathrm{seq}}^s)
\right),
\end{equation}
where $\omega_s$ weights each injection stage and $M_s$ selects valid tokens or hands.
The overall objective can be written as,
\begin{equation}
\mathcal L
=\mathcal L_{\mathrm{peak}}
+\mathcal L_{\mathrm{feat}}
+\lambda_{\mathrm{mid}}\mathcal L_{\mathrm{mid}}
+\lambda_{\mathrm{resp}}\mathcal L_{\mathrm{resp}},
\end{equation}
where $\lambda_{\mathrm{mid}}$ and $\lambda_{\mathrm{resp}}$ are the loss weights.
At inference, $\mathcal P$ predicts pose-evolution priors from the input image and pose, and $\mathcal A_{\mathrm{img}}$ injects them into $\mathcal R$ to produce the refined skeleton $\widehat P$.
The rendered skeleton and original image condition the task-adapted Qwen-Image-Edit-2511 editor~\cite{qwen2025imageedit2511} to realize the planned pose changes.

\section{API Benchmark}

\begin{figure*}[t]
    \centering
    \includegraphics[width=0.9\textwidth]{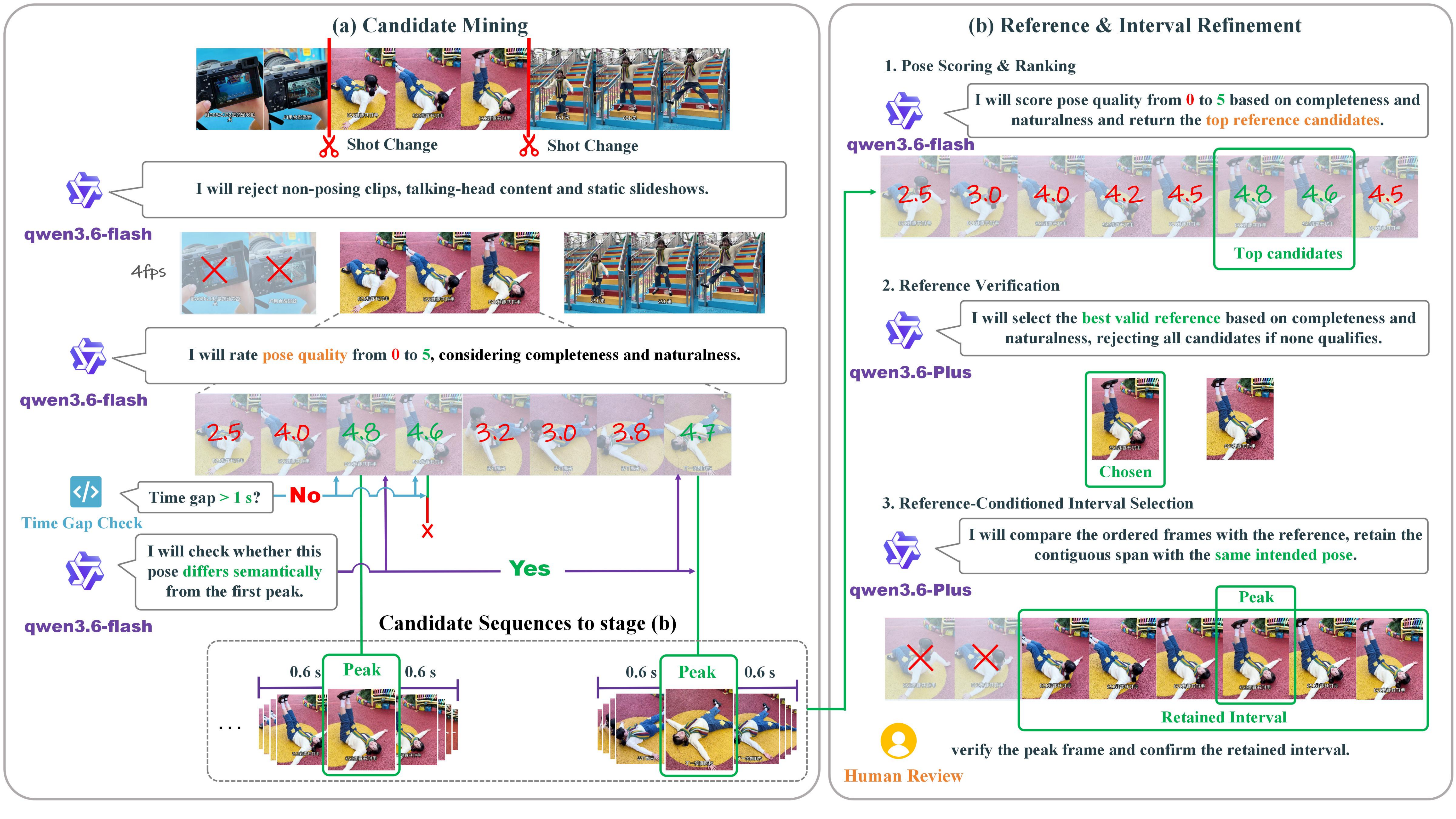}
    \vspace{-1em}
    \caption{API benchmark construction. We extract frames depicting the same intended action from real-world posing videos and select a peak reference with high pose completeness and naturalness.
Each reference is paired with frames requiring refinement from the same subject and scene, forming a refinement group that preserves the temporal order of the source frames.}
    \label{fig:dataset}
    \vspace{-0.5em}
\end{figure*}
Training for pose improvement requires pairing input frames with more complete references that preserve the intended action. These pairs specify the refinement target, while temporal observations of the same action provide the context needed to learn pose-evolution priors. We therefore construct the API benchmark from real-world videos, organizing frames requiring refinement around shared peak references. Each refinement group provides paired supervision and preserves the temporal context needed to learn how poses evolve over time.

\noindent\textbf{Peak and Interval Selection.}
As illustrated in Fig.~\ref{fig:dataset}(a), we collect videos from Xiaohongshu, Douyin, and YouTube and obtain valid clips through shot segmentation and content filtering with Qwen3.6-Flash~\cite{alibaba2026qwen36flash}. We sample each clip at 4 fps and remove near-duplicate frames. Qwen3.6-Flash evaluates pose completeness and naturalness to identify high-quality anchors, retaining temporally separated candidates depicting distinct intended poses. Around each anchor, we extract a dense sequence at the native frame rate within a $\pm0.6$ s window, bounded by the source clip.
As shown in Fig.~\ref{fig:dataset}(b), Qwen3.6-Flash re-ranks the dense observations and proposes reference candidates. Qwen3.6-Plus~\cite{alibaba2026qwen36plus} selects a qualifying peak frame $I_g^{\mathrm{peak}}$ and identifies a contiguous interval that contains it and preserves the intended pose. Windows without a qualifying reference are discarded. Human reviewers verify each peak and interval, replacing the reference, adjusting boundaries, or discarding the group when necessary. Verified frames requiring refinement are retained in temporal order as $\mathcal B_g=(I_{g,j}^{\mathrm{bad}})_{j=1}^{n_g}$, where $n_g$ denotes their number.

\noindent\textbf{Refinement Pair Construction.}
Each source frame $I_{g,j}^{\mathrm{bad}}$ is paired with its shared peak reference. We detect people with RTMDet-M~\cite{lyu2022rtmdet} and retain 67 keypoints from the output of Sapiens2-1B Goliath-308~\cite{khirodkar2026sapiens2}. To compensate for camera-induced offsets, we align the peak to the source using valid hip or shoulder correspondences. Both images and their spatial annotations are cropped to their common valid region. We use Qwen Image 2.0~\cite{alibaba2026qwenimage20} to remove subtitles and other distracting overlays.
We denote the aligned pair by
$\mathcal Q_{g,j}=(\widetilde I_{g,j}^{\mathrm{bad}},\widetilde I_{g,j}^{\mathrm{peak}})$.
Pairs sharing a peak reference form a refinement group
$\mathcal G_g=(\mathcal Q_{g,j})_{j=1}^{n_g}$,
where $j$ indexes source frames in temporal order.
The benchmark contains 5,792 pairs across 1,920 refinement groups for training and 217 pairs across 78 groups for evaluation, with no original video shared between the two splits.

\section{Experiments}
\begin{figure*}[t]
    \centering
    \includegraphics[width=\textwidth]{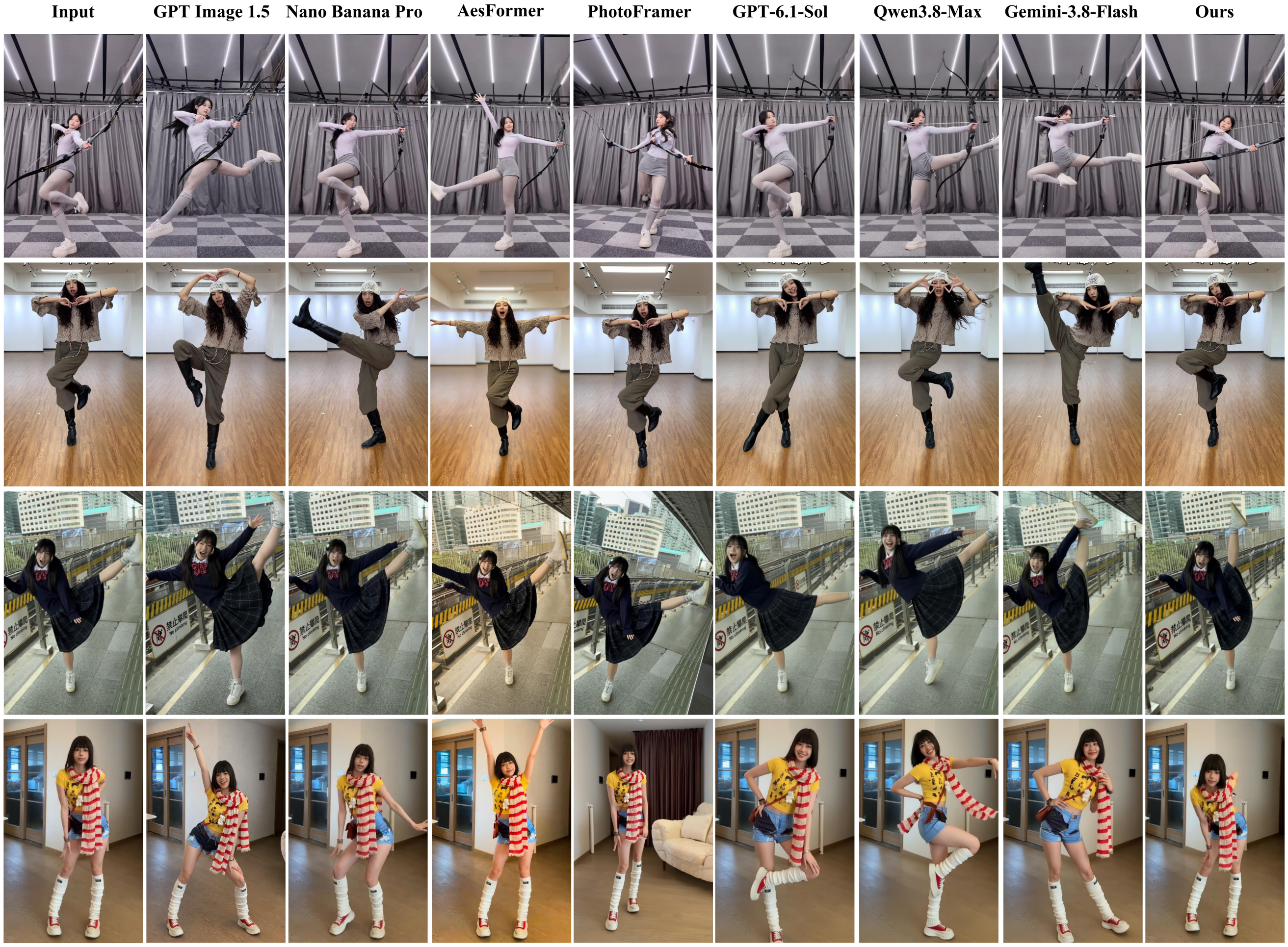}
 \caption{Qualitative comparison with methods for portrait pose refinement. PoseCue produces more complete and expressive poses while preserving the intended action and scene content.}
    \label{fig:mainresult}
\end{figure*}
\begin{table}[!b]
    \centering
    \small
    \caption{Quantitative comparisons with baselines.}
    \label{tab:main_results}
    \setlength{\tabcolsep}{3pt}
    \renewcommand{\arraystretch}{1.08}

    \begin{tabularx}{\columnwidth}{
        @{}l
        *{4}{>{\centering\arraybackslash}X}
        @{}
    }
        \toprule
        Method & PI$\uparrow$ & SP$\uparrow$ & AN$\uparrow$ & Avg.$\uparrow$ \\
        \midrule

        \rowcolor{gray!10}
        \multicolumn{5}{c}{\textbf{Direct Editing with Proprietary Models}} \\
        \midrule
        GPT Image 1.5   & 2.372 & 3.576 & 4.236 & 3.395 \\
        Nano Banana Pro & 2.790 & 3.832 & 4.269 & 3.630 \\

        \midrule
        \rowcolor{gray!10}
        \multicolumn{5}{c}{\textbf{Open-Source Aesthetic Photo Enhancement}} \\
        \midrule
        AesFormer           & 1.980 & 3.063 & 4.243 & 3.095 \\
        PhotoFramer-preview & 2.400 & 3.565 & 4.206 & 3.390 \\

        \midrule
        \rowcolor{gray!10}
        \multicolumn{5}{c}{\textbf{Editing with Plans from Proprietary Models}} \\
        \midrule
        GPT-6.1-Sol + Qwen      & 2.994 & 4.085 & \textbf{4.285} & 3.788 \\
        Qwen3.8-Max + Qwen      & 2.337 & 3.687 & 4.265 & 3.430 \\
        Gemini-3.8-Flash + Qwen & 2.265 & 3.506 & 4.234 & 3.335 \\

        \midrule
        \textbf{PoseCue (Ours)}
            & \textbf{3.372}
            & \textbf{4.471}
            & 4.252
            & \textbf{4.032} \\
        \bottomrule
    \end{tabularx}
    \vspace{-0.5em}
\end{table}
\subsection{Implementation Details}
\noindent\textbf{Pose Planner Training.}
We resize input images to $512\times512$ for the single-frame planner and $768\times768$ for the temporal encoder.
Both are trained using AdamW with a weight decay of $0.01$ and gradient norm clipping at $1.0$, following a three-epoch learning-rate warmup and cosine decay.

\noindent\textbf{Image Editor Fine-Tuning.}
We apply Face-Aware Fine-Tuning to Qwen-Image-Edit-2511~\cite{qwen2025imageedit2511}.
An ellipse fitted to the target head undergoes Gaussian feathering and mapping to latent space to produce a soft mask $M$.
The flow-matching loss~\cite{lipman2023flow} is weighted by $1+7M$ and normalized by the mean weight.
More details are provided in the \textit{Suppl}.

\subsection{Comparative Evaluation}
Fig.~\ref{fig:intro} illustrates the three baseline categories.
For direct editing, GPT Image 1.5~\cite{openai2025gptimage15} and Nano Banana Pro~\cite{raisinghani2025nanobananapro} receive the input image and a shared pose-refinement instruction.
We evaluate photo edit planning with AesFormer~\cite{du2026aesformer} and PhotoFramer-preview~\cite{you2026photoframer}.
For VLM-guided editing, GPT-6.1 Sol~\cite{openai2026gpt61sol}, Qwen3.8-max~\cite{alibaba2026qwen38max}, or Gemini 3.8 Flash~\cite{google2026gemini38flash} proposes pose refinements that Qwen-Image-Edit-2511~\cite{qwen2025imageedit2511} executes with pretrained weights.

\noindent\textbf{Evaluation Protocol.}
We evaluate methods in terms of pose improvement, preservation of the intended action, and naturalness, combining scoring and preference evaluations to assess PoseCue's overall effectiveness.

For task scoring, GPT-6.1 Sol~\cite{openai2026gpt61sol}, Claude Sonnet 5.5~\cite{anthropic2026claudesonnet55}, and Gemini 3.8 Flash~\cite{google2026gemini38flash} independently examine the input and output images to assess Pose Improvement (PI), Semantic Preservation (SP), and Action Naturalness (AN), each on a five-point scale.
High SP may reflect conservative editing, whereas high PI may accompany deviations from the intended action; together, they characterize the balance between pose improvement and intent preservation.
AN assesses whether pose refinement preserves the anatomical plausibility and action naturalness supported by the editor's human-body priors.
Scores are averaged across test samples and the three VLMs.
For pairwise preference evaluation, both VLMs and human raters compare PoseCue with each baseline.
The three VLMs evaluate the full test set.
For human evaluation, we randomly select one sample from each refinement group in the test set, yielding 78 samples shared across all baseline comparisons and evaluated by 37 volunteers.
Raters select the better output or a tie for each of PI, SP, and AN.
We compute tie-adjusted
win rates as
$(W + 0.5T)/(W + T + L) \times 100\%$,
where $W$, $T$, and $L$ denote the aggregated counts of
PoseCue's wins, ties, and losses, respectively.
Ethical considerations, participant consent, data usage and release policies are in the \textit{Suppl}.

\begin{table*}[!t]
    \centering
    \small
    \caption{Tie-adjusted win rates of PoseCue against baselines.}
    \label{tab:pairwise_preferences}
    \setlength{\tabcolsep}{2pt}
    \renewcommand{\arraystretch}{1.12}

    \begin{tabular*}{\textwidth}{
        @{\extracolsep{\fill}}l*{12}{c}@{}
    }
        \toprule
        \multirow{2}{*}{PoseCue vs.}
        & \multicolumn{4}{c}{PI (\%) $\uparrow$}
        & \multicolumn{4}{c}{SP (\%) $\uparrow$}
        & \multicolumn{4}{c}{AN (\%) $\uparrow$} \\
        \cmidrule(lr){2-5}
        \cmidrule(lr){6-9}
        \cmidrule(lr){10-13}

        & {\scriptsize\makecell{GPT-6.1\\Sol}}
        & {\scriptsize\makecell{Gemini-3.8\\Flash}}
        & {\scriptsize\makecell{Claude\\Sonnet 5.5}}
        & Human
        & {\scriptsize\makecell{GPT-6.1\\Sol}}
        & {\scriptsize\makecell{Gemini-3.8\\Flash}}
        & {\scriptsize\makecell{Claude\\Sonnet 5.5}}
        & Human
        & {\scriptsize\makecell{GPT-6.1\\Sol}}
        & {\scriptsize\makecell{Gemini-3.8\\Flash}}
        & {\scriptsize\makecell{Claude\\Sonnet 5.5}}
        & Human \\
        \midrule

        \pairwiserow
        \multicolumn{13}{@{}c@{}}{\textbf{Direct Editing with Proprietary Models}} \\
        \midrule
        GPT Image 1.5
        & 91.24 & 80.41 & 87.33 & 79.05
        & 82.72 & 85.48 & 86.64 & 84.29
        & 48.85 & 49.77 & 45.85 & 53.81 \\

        Nano Banana Pro
        & 73.50 & 71.20 & 71.89 & 68.81
        & 76.73 & 73.27 & 73.27 & 72.94
        & 45.62 & 44.01 & 48.85 & 50.00 \\

        \midrule
        \pairwiserow
        \multicolumn{13}{@{}c@{}}{\textbf{Open-Source Aesthetic Photo Enhancement}} \\
        \midrule
        AesFormer
        & 94.93 & 87.79 & 87.79 & 80.00
        & 90.55 & 90.32 & 87.10 & 86.19
        & 53.69 & 54.15 & 55.76 & 65.24 \\

        PhotoFramer-preview
        & 90.09 & 81.11 & 71.20 & 87.50
        & 74.88 & 72.35 & 70.28 & 86.00
        & 52.53 & 64.75 & 60.83 & 78.00 \\

        \midrule
        \pairwiserow
        \multicolumn{13}{@{}c@{}}{\textbf{Editing with Plans from Proprietary Models}} \\
        \midrule
        GPT-6.1-Sol + Qwen
        & 71.89 & 66.82 & 70.51 & 70.00
        & 72.58 & 66.82 & 69.35 & 67.62
        & 47.70 & 43.78 & 48.62 & 53.33 \\

        Qwen3.8-Max + Qwen
        & 90.78 & 81.11 & 89.86 & 75.23
        & 81.34 & 83.87 & 88.48 & 81.65
        & 46.54 & 52.30 & 66.59 & 63.30 \\

        Gemini-3.8-Flash + Qwen
        & 88.25 & 82.26 & 90.78 & 75.23
        & 83.41 & 83.87 & 90.32 & 78.97
        & 45.39 & 46.77 & 73.50 & 64.02 \\

        \bottomrule
    \end{tabular*}
\end{table*}
\noindent\textbf{Results.}
Table~\ref{tab:main_results} shows that PoseCue ranks first in PI, SP, and average score.
Its AN exceeds that of both photo edit planning methods and is only slightly below the highest score.
Methods without explicit skeletal constraints can rely more freely on the editor's own priors; PoseCue nevertheless achieves near-best naturalness while adhering to predicted pose guidance.
Table~\ref{tab:pairwise_preferences} further reports pairwise comparison results under VLM and human evaluation.
Qualitative results in Fig.~\ref{fig:mainresult} show that PoseCue enhances pose expressiveness while preserving the intended action, whereas competing methods exhibit semantic deviations or unnatural joint~and~limb~configurations.

\subsection{Ablation Studies}
\begin{table}[t]
    \centering
    \small
    \caption{Effect of explicit pose planning.}
    \label{tab:ablation1_planning}
    \setlength{\tabcolsep}{4pt}
    \renewcommand{\arraystretch}{1.08}

    \begin{tabularx}{\columnwidth}{
        @{}l
        *{4}{>{\centering\arraybackslash}X}
        @{}
    }
        \toprule
        Method & PI$\uparrow$ & SP$\uparrow$ & AN$\uparrow$ & Avg.$\uparrow$ \\
        \midrule
        w/o Planner & 3.193 & 3.984 & 4.205 & 3.794 \\
        \textbf{PoseCue (Ours)}
        & \textbf{3.372} & \textbf{4.471} & \textbf{4.252} & \textbf{4.032} \\
        \bottomrule
    \end{tabularx}
\end{table}
\begin{figure}[t]
    \centering
    \includegraphics[width=\columnwidth]{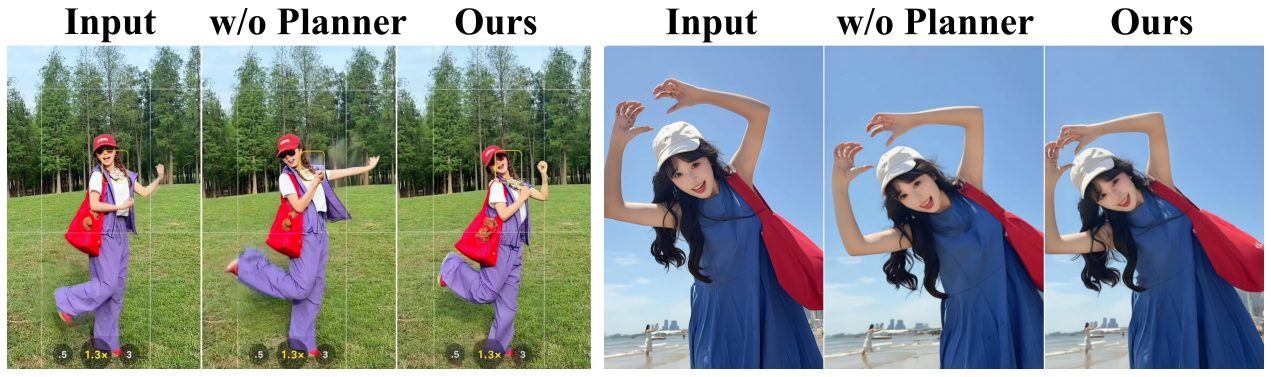}
    \vspace{-1.5em}
\caption{Qualitative effect of explicit pose planning.}
    \label{fig:ablation1}
    \vspace{-0.5em}
\end{figure}

\noindent\textbf{Effect of Explicit Pose Planning.}
To assess explicit keypoint-based pose planning, we directly fine-tune Qwen-Image-Edit-2511 on input images and generic pose refinement instructions.
Table~\ref{tab:ablation1_planning} shows that the model without explicit pose planning preserves action intent less effectively, with SP dropping from PoseCue’s 4.471 to 3.984 and lower PI and AN scores.
Fig.~\ref{fig:ablation1} further shows that the model without the planner tends to alter the original arm movements or gesture relationships, whereas PoseCue improves pose completeness while preserving the intended action.
\begin{table}[t]
\centering
\caption{Effect of pose-evolution prior distillation.}
\label{tab:ablation2_prior}
\small
\setlength{\tabcolsep}{3pt}
\renewcommand{\arraystretch}{1.15}
    \begin{tabularx}{\columnwidth}{
@{}lccc
*{3}{>{\centering\arraybackslash}X}
@{}
}
\toprule
\multirow{2}{*}{Setting}
& \multirow{2}{*}{$\mathcal R$}
& \multirow{2}{*}{$\mathcal P$}
& \multirow{2}{*}{$\mathcal E$}
& \multicolumn{3}{c}{NME (\%) $\downarrow$} \\
\cmidrule(lr){5-7}
& & & & Body & Finger & Overall \\
\midrule
w/o prior
& \checkmark & -- & --
& 4.0771 & 5.9873 & 5.1671 \\
Multi-frame prior
& \checkmark & -- & \checkmark
& 2.3278 & 3.6379 & 3.0603 \\
\textbf{PoseCue (Ours)}
& \checkmark & \checkmark & --
& 2.3488 & 3.7277 & 3.1176 \\
\bottomrule
\end{tabularx}
\vspace{-0.5em}
\end{table}

\begin{figure}[t]
    \centering
    \includegraphics[width=\columnwidth]{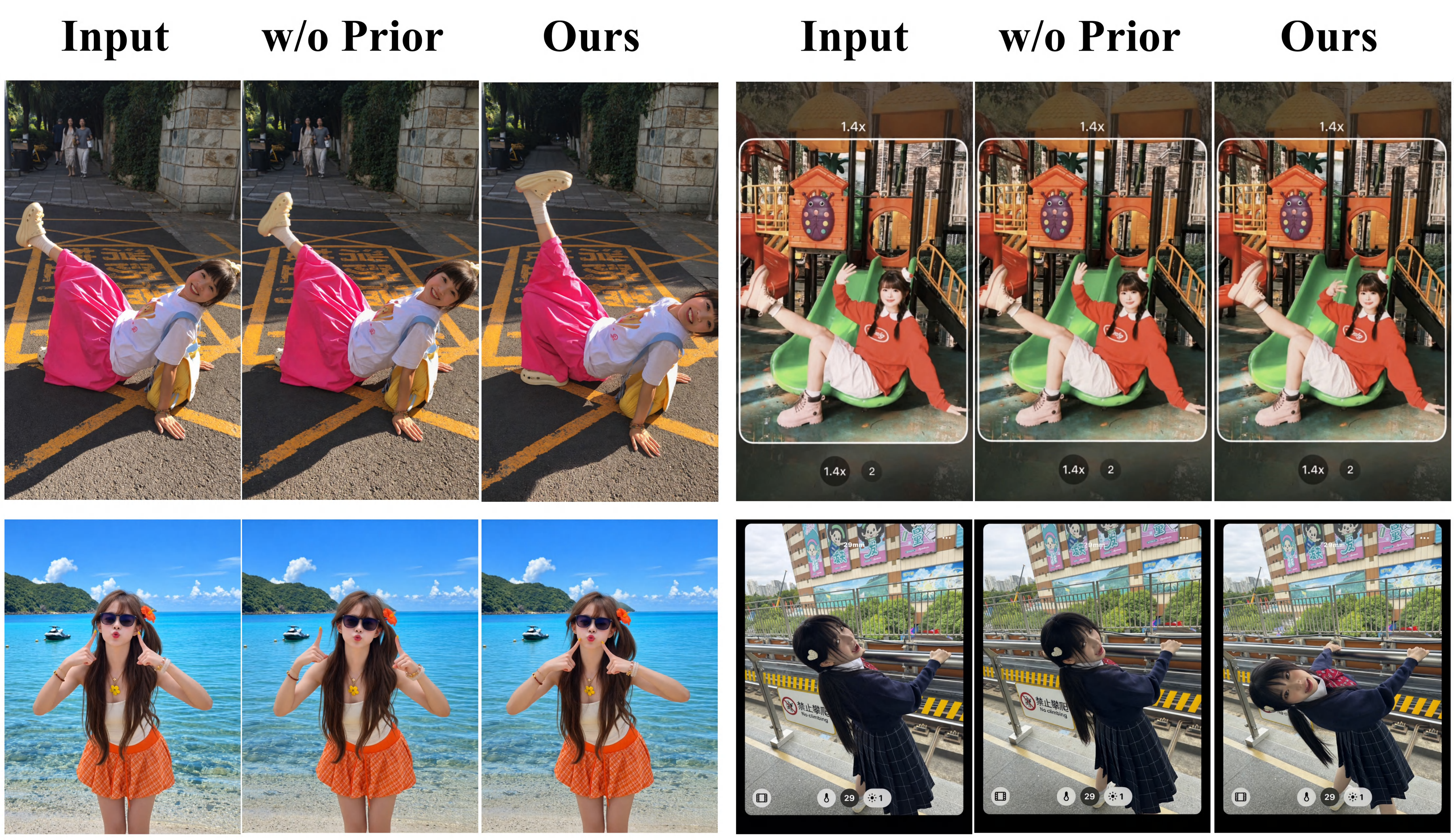}
    \vspace{-1.5em}
\caption{Qualitative effect of pose-evolution prior.}
    \label{fig:ablation2}
    \vspace{-1em}
\end{figure}

\noindent\textbf{Effect of Pose-Evolution Prior Distillation.}
We compare PoseCue, which employs priors predicted by $\mathcal P$ from a single image to guide refinement, with two settings: the Hierarchical Pose Refiner $\mathcal R$ without priors and $\mathcal R$ guided by multi-frame priors from $\mathcal E$. The no-prior baseline is trained directly with peak supervision.
We report normalized mean error (NME, \%) against aligned peak keypoints, normalized by the square root of the person bounding-box area in the input image.
Body, Finger, and Overall cover 27 body keypoints, 40 finger keypoints, and their union, respectively.
Each metric is computed over valid keypoints within each image and then averaged equally across images.
As shown in Table~\ref{tab:ablation2_prior}, our single-image predicted priors reduce errors across both body and finger keypoints compared with direct peak-supervised training, lowering overall NME from 5.1671 to 3.1176.
The resulting performance also approaches that obtained with multi-frame priors (3.0603 overall NME), supporting the transfer of pose-evolution guidance to single-image refinement.
Qualitative results in Fig.~\ref{fig:ablation2} further show that the refiner trained without priors can produce conservative adjustments or changes that deviate from the intended action, whereas PoseCue produces more complete poses while preserving the intent.

\section{Conclusion}
We introduced Autonomous Pose Improvement (API) task and presented PoseCue framework, which decouples pose planning from image editing through explicit skeleton conditioning.
PoseCue guides coarse-to-fine pose refinement with spatiotemporal pose-evolution priors distilled from real-world action sequences, mitigating the ambiguity caused by missing temporal context in a single photograph.
We further established an API benchmark with refinement groups that preserve temporal order and action semantics to support training and evaluation.
Extensive experiments demonstrate that PoseCue outperforms existing methods in pose improvement and intent preservation.

\noindent\textbf{Limitations.}
Our method currently focuses on single-person pose improvement, leaving coordination among subjects and compositional balance in multi-person scenes unexplored.
Pose predictions are also constrained by the input image boundaries, limiting adjustments that require the body to extend beyond the frame.
Future work will explore coordinated pose improvement for multiple subjects and joint planning of pose and image framing.
\FloatBarrier
\section*{LLM Usage Statement}
We used generative AI tools in benchmark construction, as components of the proposed method, as comparison models and automated evaluators, and for assistance with code development and manuscript preparation.
For benchmark construction, Qwen3.6-Flash and Qwen3.6-Plus were used to annotate and filter real-world video frames, including assessing action consistency, pose completeness, and naturalness to select peak frames and construct refinement pairs. We also used Qwen Image 2.0 to remove subtitles and other distracting overlays from benchmark images.
Qwen-Image-Edit-2511 served as the pretrained image editor adapted in PoseCue.
For comparative experiments, we evaluated GPT Image 1.5, Nano Banana Pro, and language-guided baselines using GPT-6.1-Sol, Qwen3.8-Max, or Gemini-3.8-Flash with Qwen-Image-Edit-2511, as detailed in the experimental section.
GPT-6.1-Sol, Claude Sonnet 5.5, and Gemini-3.8-Flash served as automated evaluators, producing scores and pairwise preferences under the evaluation protocol described in the paper.
We used OpenAI Codex to assist with implementing and debugging experimental code.
ChatGPT was used to translate and polish author-written manuscript text, improve readability, and assist with organizing and formatting references.
The authors take full responsibility for the benchmark, implementation, experimental protocol, interpretation of results, and final manuscript, including the accuracy of all claims, references, and AI-assisted content.

{
\setlength{\parfillskip}{0pt plus 1fil}
\finalhyphendemerits=5000\relax
\small
\bibliographystyle{ieeenat_fullname}
\bibliography{main}
}
\clearpage
\appendix
\section*{Supplementary Material}
\noindent The supplementary material is organized as follows.
\begingroup
\hypersetup{linkcolor=red}
\begin{list}{\textendash}{%
  \setlength{\leftmargin}{1.4em}%
  \setlength{\topsep}{5pt}%
  \setlength{\itemsep}{3pt}%
  \setlength{\parsep}{0pt}}
  \item Implementation and training details in Sec.~\ref{sec:implementation}.
  \item Benchmark construction pipeline in Sec.~\ref{sec:benchmark_pipeline}.
  \item Evaluation protocols and metrics in Sec.~\ref{sec:evaluation}.
  \item Additional experiments and analysis in Sec.~\ref{sec:supp_ablations}.
  \item Data use, ethics, and release in Sec.~\ref{sec:data_use}.
\end{list}
\endgroup
\section{Implementation and Training Details}
\label{sec:implementation}

\subsection{Implementation Details}

\noindent\textbf{Model implementation.}
The single-frame planner consists of $\mathcal{R}$, $\mathcal{P}$, and $\mathcal{A}_{\mathrm{img}}$. It takes a $512\times512$ person crop, 67 two-dimensional keypoints with confidence scores (27 body/head/foot and 40 finger landmarks), and a three-component frame-level geometric descriptor. $\mathcal{R}$ and $\mathcal{P}$ share a lightweight CNN with GroupNorm and GELU, producing 64-channel features at strides 4, 8, and 16. $\mathcal{R}$ uses hidden dimension 128, four attention heads, and FFN expansion ratio 2.
In normalized coordinates on the $512\times512$ canvas, $\tanh$ limits pose offsets and hand translation to $0.3$ and $0.1$ per coordinate, and hand rotation to $45^\circ$. Finger offsets are bounded by the smaller of $18\%$ of the hand span and $16$ canvas pixels; hand adjustments are gated.

Both $\mathcal{E}$ and $\mathcal{P}$ use four blocks with hidden dimension 256 and eight attention heads; $\mathcal{E}$ shares its blocks across the two subpaths. $\mathcal{P}$ uses FFN dimension 512, dropout 0.05, and a LayerNorm--Linear(256,128)--GELU--LayerNorm readout.
The intermediate prior is extracted after the second complete block of $\mathcal{P}$ using the final output's shared readout, with gradients stopped only for the readout parameters.
Skeletal-neighbor attention uses dimension 64, two heads, and a learnable residual coefficient initialized to 0.01. Both prior outputs have size $29\times128$, and adapters have hidden dimension 128.
$\mathcal{E}$ uses ResNet-50 (stem through \texttt{layer3}) with torchvision \texttt{IMAGENET1K\_V2} weights. Full frames are resized with aspect ratio preserved and padded to $768\times768$, yielding 512- and 1024-channel features at strides 8 and 16. For both $\mathcal{E}$ and $\mathcal{P}$, global readout uses all stride-16 tokens; local readout samples a $5\times5$ grid at each of two scales, giving 50 candidates per body part.

\noindent\textbf{Initialization and parameter transfer.}
The pretrained prior-free $\mathcal{R}$ initializes the encoder-guided refiner; non-visual modules of $\mathcal{E}$, the reconstruction head, and $\mathcal{A}_{\mathrm{seq}}$ start randomly. The joint-training epoch-109 checkpoint is fixed for supervision of $\mathcal{P}$. It also initializes all compatible $\mathcal{R}$ parameters, including the shared backbone, and transfers $\mathcal{A}_{\mathrm{seq}}$ to the independently trained $\mathcal{A}_{\mathrm{img}}$.

\noindent\textbf{Positional encoding.}
For observation $i$, $\mathcal{E}$ maps the descriptor
\begin{equation}
    \left[-\frac{d_i}{D},\frac{d_a-d_i}{D},g_i,s\right],
    \qquad D=\max\left(1,\max_j d_j\right),
\end{equation}
through Linear(4,256)--GELU--Linear(256,256) and adds it to the within-frame representation. Here $d_i$ and $d_a$ are the observation and anchor distances to the peak, and $s$ identifies the side of the peak. Observations are ordered toward the peak. With $g_0=0$, subsequent gaps are $g_i=\log(1+|t_i-t_{i-1}|)$, where $t_i$ is the midpoint of the frame's recorded time interval. If either timestamp is missing, $g_i=-|d_i-d_{i-1}|/D$.

\subsection{Training and Inference Details}

\noindent\textbf{Planner training.}
We use AdamW with weight decay 0.01, gradient clipping at norm 1.0, and FP32 with TF32 disabled. Each phase uses three warmup epochs followed by cosine decay to $0.1$ times its base learning rate. $\mathcal{R}$ and its shared backbone are pretrained from scratch without priors for 100 epochs, with batch size 16 and learning rate $10^{-4}$.
Encoder training uses batch size 32 and base learning rates of $3\times10^{-5}$ for non-visual $\mathcal{E}$ and the reconstruction head, and $10^{-4}$ for $\mathcal{A}_{\mathrm{seq}}$. Initially, $\mathcal{R}$ and its backbone are frozen. Joint training starts from this phase's epoch-19 checkpoint and continues for 140 epochs, additionally updating non-visual $\mathcal{R}$ at $10^{-4}$. Model weights are retained, but the optimizer and learning-rate schedule restart. Eligible non-anchor observations are masked with probability 0.25. The reconstruction weight stays at 0.3 for the first 10 cumulative encoder-training epochs, decreases linearly to 0.03 at epoch 50, and remains fixed; this cumulative count continues across the phase transition.

We then train $\mathcal{P}$, $\mathcal{A}_{\mathrm{img}}$, and non-visual $\mathcal{R}$ for 80 epochs with batch size 32. The base rate of $\mathcal{P}$ is $10^{-4}$. For epochs 1--20, $\mathcal{R}$ is frozen and the adapter rate is $3\times10^{-5}$. At epochs 21, 22, and 23, the refiner rate increases by $10^{-5}$ per epoch to $3\times10^{-5}$, while the adapter rate rises in three equal steps to $10^{-4}$; both then remain fixed. All base rates follow the phase's warmup and cosine schedule.
The predictor is trained with
\[
    \mathcal{L}
    = \mathcal{L}_{\mathrm{peak}}
    + \mathcal{L}_{\mathrm{feat}}
    + 0.1\,\mathcal{L}_{\mathrm{mid}}
    + 0.5\,\mathcal{L}_{\mathrm{resp}}.
\]
Within $\mathcal{L}_{\mathrm{resp}}$, the body, hand-translation, and hand-rotation terms have weights of $0.5$, $0.25$, and $0.25$, respectively.

\noindent\textbf{Image editor fine-tuning.}
We apply LoRA to pretrained Qwen-Image-Edit-2511 with frozen base parameters, rank and alpha both 16, targeting \texttt{to\_q}, \texttt{to\_k}, \texttt{to\_v}, \texttt{add\_q\_proj}, \texttt{add\_k\_proj}, and \texttt{add\_v\_proj}. Computation uses BF16; base weights are stored and prepared in FP8 E4M3FN.
We optimize the LoRA parameters using AdamW with $\beta=(0.9,0.999)$ and weight decay $0.01$. The batch size and gradient accumulation steps are both 1, giving an effective batch size of 1. The learning rate is one third of $5\times10^{-5}$ for the first five optimizer updates of the entire fine-tuning run and remains at $5\times10^{-5}$ thereafter. This initial reduced-rate period is applied only once and is not repeated at the transition to the second training stage.

Training conditions on the source portrait and target-keypoint rendering (including the head ellipse and valid nose marker), supervised by the target photograph, with the instruction in Section~\ref{sec:evaluation_prompts}. Targets are resized and center-cropped to at most 921,600 pixels, with dimensions divisible by 16. Two passes over all 5,792 training pairs are followed by one pass over 3,032 balanced pairs: 1,516 fixed head-related pairs and 1,516 sampled without replacement from the remainder.

\noindent\textbf{Image editor inference.}
At inference time, the editor receives the source portrait
and the planner-predicted pose rendering, using the instruction
in Section~\ref{sec:evaluation_prompts}.
We use 40 sampling steps and a classifier-free guidance
scale of 4.0.

\section{Benchmark Construction Pipeline}
\label{sec:benchmark_pipeline}

The pipeline comprises candidate mining, reference and interval refinement, and human verification and image cleanup. Task-specific prompt instructions appear in the boxes, with shared rules and processing details in the text. Initial anchors are selected chronologically rather than by local score maximization. Temporal separation of more than one second applies only to initial anchors; interval selection depends on action semantics.

\noindent\textbf{Shared assessment rules.}
Filtering and pose assessment use visible evidence, without inferring unobserved actions or hidden anatomy. Appearance, clothing, color, lighting, background aesthetics, and beautification are disregarded. Camera motion or zoom is not treated as human motion; normal occlusion and foreshortening are not treated as anatomical errors. Larger, more exaggerated, or more complex movements do not inherently indicate better poses.

\subsection{Candidate Mining}

\noindent\textbf{Shot-level clip filtering.}
We segment source videos into shots and sample each clip at 2~fps across its full duration, including its first and last frames. Ordered samples with frame IDs and timestamps are jointly provided to Qwen3.6-Flash for a clip-level decision. Clips with observable body-pose, gesture, or action progression are retained; speaking alone does not warrant exclusion when such changes are present.

\begin{poseprompt}
\small
Determine whether the ordered frames jointly depict a clip suitable for intent-preserving human pose improvement. Exclude:
\begin{enumerate}
    \item \textbf{Irrelevant content:} No human pose can be analyzed, or the main content is unrelated to human actions.
    \item \textbf{Static image display:} Still photographs, slideshows, or image transitions whose changes arise from zooming, panning, or transitions rather than actual human motion.
    \item \textbf{Nearly static talking head:} Speech with negligible body, arm, or gesture changes; movement is largely limited to the mouth or slight head motion.
\end{enumerate}
\end{poseprompt}

\noindent\textbf{Initial anchor selection.}
We sample retained clips at 4~fps and remove near-duplicate frames. After scoring these coarse observations, we select anchors chronologically using temporal separation and action semantics.

\noindent\textbf{Coarse-frame scoring.}
Qwen3.6-Flash jointly receives ordered frames with IDs and timestamps and scores each using temporal context. Scores permit intermediate values to one decimal place. Scores above 4.5 require both completeness and naturalness to approach reference quality; strength in one cannot offset a clear defect in the other. These scoring rules also apply to dense frames.

\begin{poseprompt}
Use neighboring frames to understand the action and score each frame from 0 to 5, to one decimal place. Assess both:
\begin{enumerate}
    \item \textbf{Completeness and expressiveness:} How fully and clearly the pose expresses the ongoing action.
    \item \textbf{Naturalness:} Coordination of the visible body and hands, plausible joint configurations, and relevant support and contact.
\end{enumerate}

\noindent\textbf{Scoring rubric.}
\begin{itemize}
    \item \textbf{0:} No discernible or assessable human pose.
    \item \textbf{1:} Clearly incomplete action expression or severely implausible pose.
    \item \textbf{2:} An underdeveloped action or obvious lack of coordination.
    \item \textbf{3:} A recognizable action with clear room to improve completeness or naturalness.
    \item \textbf{4:} A relatively complete, generally natural pose with identifiable room for improvement.
    \item \textbf{5:} A fully and clearly expressed, natural action suitable as a high-quality reference.
\end{itemize}
\end{poseprompt}

\noindent\textbf{Chronological filtering and semantic comparison.}
The script selects the first frame in temporal order with a score strictly above 4.5 as the initial anchor. It then scans subsequent frames, considering only those above the same threshold. A candidate is skipped if its timestamp is at most one second after the previously retained anchor; otherwise, Qwen3.6-Flash compares their action semantics. Only a semantically distinct candidate becomes a new anchor and updates the comparison reference. Skipped candidates leave that reference unchanged.
Temporal gaps are computed directly from timestamps. An accepted initial anchor is not replaced merely because a later frame has a higher score; finer reference selection occurs during dense-frame processing.

\begin{poseprompt}
Determine whether image A, the previously retained anchor, and image B, the current candidate, express the same action intent.

Compare the action category and principal body movement, key gestures, action direction or target, and human--object interaction meaning. Different completion stages of one action may share the same semantics. Minor joint displacements or changes in angle, composition, or camera viewpoint alone do not establish a semantic difference. A clear change in action category, key gesture, action target, or interaction meaning indicates different semantics.
\end{poseprompt}

Insufficient evidence is not taken as proof of different semantics. Uncertain candidates are reviewed manually before subsequent filtering continues.

\subsection{Reference \& Interval Refinement}

\noindent\textbf{Dense-frame scoring.}
Around each initial anchor, we extract a $\pm0.6$~s window bounded by its source clip. All frames are sampled at the native frame rate and provided to Qwen3.6-Flash in temporal order with IDs and timestamps. The coarse-frame scoring criteria and strict $>4.5$ threshold are reused. Neither the window center nor the initial anchor is presumed best, and a reference need not be stationary.

\begin{poseprompt}
Score every dense frame from 0 to 5, to one decimal place. Compare neighboring frames for action completeness, clarity, key gestures, and coordination of the visible body, hands, joints, and relevant support and contact.

\noindent\textbf{Scoring rubric.}
\begin{itemize}
    \item \textbf{0:} No discernible or assessable human pose.
    \item \textbf{1:} Clearly incomplete action expression or severely implausible pose.
    \item \textbf{2:} An underdeveloped action or obvious lack of coordination.
    \item \textbf{3:} A recognizable action with clear room to improve completeness or naturalness.
    \item \textbf{4:} A relatively complete, generally natural pose with identifiable room for improvement.
    \item \textbf{5:} A fully and clearly expressed, natural action suitable as a high-quality reference.
\end{itemize}

Retain frames scoring strictly above 4.5 as reference candidates.
\end{poseprompt}

Candidates are ranked by decreasing score, with ties retained in temporal order rather than artificially separated. The script checks the candidate list against individual scores. A qualifying frame is not required; windows without a candidate above the threshold are discarded.

\noindent\textbf{Peak reference verification.}
Qwen3.6-Plus receives the scored candidates with their IDs and the ordered window context. It verifies completeness and naturalness jointly rather than automatically choosing the highest-scoring frame.

\begin{poseprompt}
Select the best qualifying peak from the supplied reference candidates. A qualifying reference must:
\begin{itemize}
    \item Express the action fully and clearly.
    \item Have natural, coordinated visible body, hand, and joint configurations.
    \item Show plausible support, contact, and human--object interactions relevant to the action.
    \item Represent the same recognizable action in the context, rather than an unrelated action.
    \item Show sufficient action detail for a reliable reference-quality judgment.
\end{itemize}

Reject the window if no candidate qualifies.
\end{poseprompt}

Windows without a qualifying peak are discarded. The final peak may differ from the initial anchor.

\noindent\textbf{Reference-conditioned interval selection.}
Qwen3.6-Plus receives the selected peak and all ordered frames in its dense window, with IDs and timestamps. Interval selection allows changes in completeness, body position, and joint angles; it does not use quality scores to exclude incomplete or less natural poses. Boundaries are set conservatively when shared intent is uncertain, with the uncertainty explained.

\begin{poseprompt}
Select a contiguous interval within the supplied window that contains the given peak and preserves its action intent.

Inspect frames backward and forward from the peak. Compare action category, whether key gestures belong to the same action progression, and consistency of action direction, target, and human--object interaction meaning.

Stop extending in a direction when the action changes, or when key gestures, action targets, or interaction meaning change substantially.
\end{poseprompt}

\subsection{Human Verification and Image Cleanup}

\noindent\textbf{Human review.}
Reviewers inspect the dense window, proposed peak, and selected interval to verify reference quality, shared action intent, target-person consistency, and interval boundaries. The peak should provide a clear, natural, and more complete expression of the same action; retained source frames should preserve its action category, key gestures, and interaction meaning while requiring improvement. In multi-person clips, all pairs must concern the same target person. Reviewers may replace the peak within the original window, adjust boundaries, or discard the group. After any replacement, all proposed source--peak pairs on both sides and the interval boundaries are reassessed. Groups without a suitable reference, consistent correspondences, or usable source frames are discarded. Accepted source frames are retained in temporal order and paired with their shared peak.

\noindent\textbf{Subtitle and overlay removal.}
We use Qwen Image 2.0 to remove superimposed subtitles and text labels, restricting edits to their occupied regions and requesting fills consistent with the surroundings. The instructions distinguish overlays from text and patterns physically present in the scene, which should remain intact. They emphasize preserving identity, facial appearance, hairstyle, clothing, body and finger poses, and human--object contact and occlusion relationships, while keeping the background, composition, image dimensions, and object positions unchanged. No additional beautification, recoloring, pose adjustment, or content addition is requested; images without relevant overlays are to remain unchanged.

\section{Evaluation Protocols and Metrics}
\label{sec:evaluation}

\subsection{Evaluation Perspectives}

API is inherently multimodal: similar under-expressed poses may admit
slightly different but equally valid refinements. Unlike unconditional
generation, where averaging across discrete modes can degrade poses,
API is strongly constrained by the source image's action intent,
anatomy, and viewpoint. Valid solutions cluster within a locally
kinematic neighborhood, allowing a single real peak frame
to provide a stable anchor for pose evolution.

This motivates distinct roles for NME and reference-free evaluation
(PI, SP, AN, and human assessment). NME measures geometric proximity
to the reference peak to assess whether the model learns the correct
refinement direction; excessive NME indicates ineffective evolution.
At lower levels, NME reaches a floor imposed by multimodal ambiguity,
reflecting variation within a reasonable pose range. Reference-free
evaluation instead combines the general visual priors of multimodal
large models with human intuition to assess plausibility, addressing
NME's limitations when outputs undergo semantic shifts.
Table~\ref{tab:supp_prior_downstream} adds reference-free image
evaluation to the prior ablation to comprehensively examine the
relationship between geometric accuracy and perceptual quality.

\subsection{Evaluation Rules}

\noindent\textbf{Keypoint evaluation.}
We compute NME between predicted keypoints and the aligned peak-frame reference, normalized by the square root of the original source-image person-box area. Reference alignment uses a fixed translation based on the bilateral hip midpoint, falling back to the shoulder midpoint when necessary. No prediction-dependent alignment is performed during evaluation.
Let $\hat{\mathbf{p}}_{ij}$ and $\mathbf{g}^{\mathrm{aligned}}_{ij}$ denote the predicted and aligned reference coordinates, and let $w_i$ and $h_i$ denote the source person-box dimensions. For a keypoint set $S$, we compute
\begin{equation}
    \mathrm{NME}(S)
    =
    \frac{100}{|\mathcal{I}_S|}
    \sum_{i\in\mathcal{I}_S}
    \frac{
        \sum_{j\in S}m_{ij}
        \left\|\hat{\mathbf{p}}_{ij}
        -\mathbf{g}^{\mathrm{aligned}}_{ij}\right\|_2
    }{
        \sqrt{w_i h_i}\sum_{j\in S}m_{ij}
    },
\end{equation}
where $m_{ij}$ is the validity mask and $\mathcal{I}_S$ contains images with at least one valid point in $S$. Valid points satisfy the annotation and crop-validity rules, with finite coordinates and finite confidence scores of at least $0.5$ in both source and reference images. Finger points additionally require a valid wrist on the same side. Confidence determines eligibility rather than a continuous weight.

Body27 includes both wrists, Finger40 excludes them, and Overall67 contains their union without double-counting. All groups use the same person-box normalization. Errors are averaged over valid points within each image and then equally across evaluable images; images without valid points for a group are excluded rather than assigned zero error. All 217 test pairs are evaluable for these three groups. Overall67 NME is distinct from the $70\%$ body/$30\%$ finger weighting used in training.

\noindent\textbf{VLM evaluation.}
The evaluation prompts and definitions of the scoring criteria are provided in Section~\ref{sec:evaluation_prompts}. Unless scores are reported separately for individual judges, we first round each judge's score to three decimal places, compute the equal-weight mean across the three judges, and round the resulting mean to three decimal places. Tables~\ref{tab:table1_gemini}, \ref{tab:table1_gpt}, and~\ref{tab:table1_claude} provide the judge-specific breakdown of Table~1 in the main paper. Table~\ref{tab:table3_vlms} provides the corresponding breakdown of the Direct SFT comparison in Table~3 of the main paper.

\begin{table}[t]
\centering
\caption{Quantitative comparison evaluated by Gemini.}
\label{tab:table1_gemini}
\small
\setlength{\tabcolsep}{3pt}
\begin{tabular}{@{}lcccc@{}}
\toprule
Method & PI$\uparrow$ & SP$\uparrow$ & AN$\uparrow$ & Avg.$\uparrow$ \\
\midrule
GPT Image 1.5           & 2.507 & 3.452 & 3.926 & 3.295 \\
Nano Banana Pro         & 2.931 & 3.654 & 3.922 & 3.502 \\
AesFormer               & 2.240 & 3.028 & 3.931 & 3.066 \\
PhotoFramer-preview     & 2.590 & 3.313 & 3.802 & 3.235 \\
GPT-6.1-Sol + Qwen      & 3.120 & 3.802 & \textbf{3.972} & 3.631 \\
Qwen3.8-Max + Qwen      & 2.581 & 3.604 & 3.912 & 3.366 \\
Gemini-3.8-Flash + Qwen & 2.502 & 3.498 & 3.899 & 3.300 \\
\midrule
PoseCue (Ours) & \textbf{3.359} & \textbf{3.963} & 3.912 & \textbf{3.745} \\
\bottomrule
\end{tabular}
\end{table}

\begin{table}[t]
\centering
\caption{Quantitative comparison evaluated by GPT.}
\label{tab:table1_gpt}
\small
\setlength{\tabcolsep}{3pt}
\begin{tabular}{@{}lcccc@{}}
\toprule
Method & PI$\uparrow$ & SP$\uparrow$ & AN$\uparrow$ & Avg.$\uparrow$ \\
\midrule
GPT Image 1.5           & 2.129 & 3.811 & 4.760 & 3.567 \\
Nano Banana Pro         & 2.770 & 4.115 & 4.917 & 3.934 \\
AesFormer               & 1.719 & 3.281 & 4.839 & 3.280 \\
PhotoFramer-preview     & 2.369 & 3.880 & 4.908 & 3.719 \\
GPT-6.1-Sol + Qwen      & 2.991 & 4.498 & 4.935 & 4.141 \\
Qwen3.8-Max + Qwen      & 2.212 & 4.074 & \textbf{4.972} & 3.753 \\
Gemini-3.8-Flash + Qwen & 2.147 & 3.793 & 4.954 & 3.631 \\
\midrule
PoseCue (Ours) & \textbf{3.719} & \textbf{4.926} & 4.931 & \textbf{4.525} \\
\bottomrule
\end{tabular}
\end{table}

\begin{table}[t]
\centering
\caption{Quantitative comparison evaluated by Claude.}
\label{tab:table1_claude}
\small
\setlength{\tabcolsep}{3pt}
\begin{tabular}{@{}lcccc@{}}
\toprule
Method & PI$\uparrow$ & SP$\uparrow$ & AN$\uparrow$ & Avg.$\uparrow$ \\
\midrule
GPT Image 1.5           & 2.479 & 3.465 & \textbf{4.023} & 3.322 \\
Nano Banana Pro         & 2.668 & 3.728 & 3.968 & 3.455 \\
AesFormer               & 1.982 & 2.880 & 3.959 & 2.940 \\
PhotoFramer-preview     & 2.240 & 3.502 & 3.908 & 3.217 \\
GPT-6.1-Sol + Qwen      & 2.871 & 3.954 & 3.949 & 3.591 \\
Qwen3.8-Max + Qwen      & 2.217 & 3.382 & 3.912 & 3.170 \\
Gemini-3.8-Flash + Qwen & 2.147 & 3.226 & 3.848 & 3.074 \\
\midrule
PoseCue (Ours) & \textbf{3.037} & \textbf{4.525} & 3.912 & \textbf{3.825} \\
\bottomrule
\end{tabular}
\end{table}

\begin{table*}[t]
\centering
\caption{Judge-specific comparison of Direct SFT and PoseCue,
expanding Table~3 of the main paper. Direct SFT corresponds to
the ordinary fine-tuning baseline denoted as w/o Planner.}
\label{tab:table3_vlms}
\small
\begin{tabular}{llcccc}
\toprule
Judge & Method & PI$\uparrow$ & SP$\uparrow$
& AN$\uparrow$ & Avg.$\uparrow$ \\
\midrule
Gemini 3.8 Flash
& Direct SFT & 3.152 & 3.594 & 3.816 & 3.521 \\
& PoseCue    & 3.359 & 3.963 & 3.912 & 3.745 \\
\midrule
GPT-6.1 Sol
& Direct SFT & 3.410 & 4.488 & 4.945 & 4.281 \\
& PoseCue    & 3.719 & 4.926 & 4.931 & 4.525 \\
\midrule
Claude Sonnet 5.5
& Direct SFT & 3.018 & 3.871 & 3.853 & 3.581 \\
& PoseCue    & 3.037 & 4.525 & 3.912 & 3.825 \\
\midrule
Equal-weight mean
& Direct SFT & 3.193 & 3.984 & 4.205 & 3.794 \\
& PoseCue    & 3.372 & 4.471 & 4.252 & 4.032 \\
\bottomrule
\end{tabular}
\end{table*}

\noindent\textbf{Human evaluation.}
We selected one sample from each test refinement group, yielding 78 samples and 546 unique PoseCue--baseline pairs across seven baselines. These were arranged into 28 questionnaires of 20 questions, covering every pair with 14 additional repeated comparisons. Questionnaires were randomly distributed among 37 volunteers, prioritizing unassigned or less frequently assigned forms. Question order was randomized, PoseCue occupied positions A and B equally often within each questionnaire, and method names were hidden.
Each question displayed the input image and two edited outputs. Participants selected ``A is better,'' ``B is better,'' or ``Tie'' separately for PI, SP, and AN. PI concerned action completeness and expressiveness within a plausible continuation of the input pose; SP concerned preservation of the action, gesture, and human--object interaction; AN concerned anatomical structure, joint articulation, support, and coordination. Participants were instructed to disregard changes limited to color, sharpness, or background appearance and to choose a tie when no clear difference was apparent.

For both VLM and human pairwise evaluations, we compute the tie-adjusted win rate as
\begin{equation}
    \mathrm{WinRate}
    =
    \frac{W+0.5T}{W+T+L}\times100\%,
\end{equation}
where $W$, $T$, and $L$ denote PoseCue's wins, ties, and losses, respectively. Table~\ref{tab:human_wtl} reports the aggregated human
W/T/L counts for all three criteria; evaluation counts
refer to response records rather than distinct image pairs.

\begin{table*}[t]
\centering
\small
\caption{Human preference results for PoseCue against seven baselines.
W/T/L denotes wins, ties, and losses from PoseCue's perspective.
$N$ is the number of valid evaluations for each criterion.}
\label{tab:human_wtl}
\setlength{\tabcolsep}{2pt}
\renewcommand{\arraystretch}{1.12}
\begin{tabular*}{\textwidth}{
    @{\extracolsep{\fill}}lr*{3}{c}@{}
}
\toprule
Baseline & $N$ & PI (W/T/L) & SP (W/T/L) & AN (W/T/L) \\
\midrule
GPT Image 1.5
    & 105 & 79 / 8 / 18 & 86 / 5 / 14 & 36 / 41 / 28 \\
Nano Banana Pro
    & 109 & 69 / 12 / 28 & 71 / 17 / 21 & 32 / 45 / 32 \\
AesFormer
    & 105 & 81 / 6 / 18 & 88 / 5 / 12 & 46 / 45 / 14 \\
PhotoFramer-preview
    & 100 & 82 / 11 / 7 & 80 / 12 / 8 & 63 / 30 / 7 \\
GPT-6.1-Sol + Qwen
    & 105 & 66 / 15 / 24 & 65 / 12 / 28 & 35 / 42 / 28 \\
Qwen3.8-Max + Qwen
    & 109 & 81 / 2 / 26 & 87 / 4 / 18 & 47 / 44 / 18 \\
Gemini-3.8-Flash + Qwen
    & 107 & 76 / 9 / 22 & 80 / 9 / 18 & 45 / 47 / 15 \\
\bottomrule
\end{tabular*}
\end{table*}

\noindent\textbf{Pose Improvement and Naturalness.}
PoseCue primarily targets pose improvement and semantic
preservation, while AN assesses whether the resulting poses
remain natural. Direct and language-guided editors are not
required to follow an explicit target skeleton, giving them
greater freedom to rely on their learned human-body priors.
Skeleton-conditioned editing may instead require balancing
adherence to the planned pose with these priors, which offers
a possible explanation for the less consistent AN advantage.
Our results show improved PI and SP alongside broadly
comparable AN scores, rather than a consistent gain in
naturalness. In VLM pairwise evaluations, AN win rates below 50\% against
some baselines indicate that PoseCue does not consistently
offer a naturalness advantage. The differing AN preference trends may reflect differences in
cue weighting: human judgments may be more influenced by
overall action coherence and expressive gestures than by
subtle local~anatomical~imperfections.

\subsection{Prompts for Evaluation}
\label{sec:evaluation_prompts}

We provide the generation prompts and a self-contained description of the scoring and pairwise-comparison instructions below, including the evaluation criteria and \mbox{required response formats}.

\noindent\textbf{PoseCue generation.}
PoseCue receives two images: the original portrait and the rendered pose predicted by the planner. The editor uses the following fixed instruction.

\begin{poseprompt}
\small
The first image provides the person's identity and appearance. The second image specifies the target body pose and head placement. Follow the head position, size, tilt, and facing direction indicated by the head ellipse and the nose marker when present. Preserve the person's identity, hairstyle, clothing, and scene as much as compatible with the requested pose. Render a natural face at the target head pose. Do not draw skeleton lines, markers, or ellipses in the output.
\end{poseprompt}

\noindent\textbf{Baseline generation.}
We give GPT Image 1.5 and Nano Banana Pro the same source image and the same \mbox{direct editing instruction}.

\begin{poseprompt}
\small
Edit the image to make the person's pose more fully realized and expressive, while preserving their identity, the background, and the implicit meaning of their existing action.
\end{poseprompt}

AesFormer and PhotoFramer receive the following task-level instruction. Both retain their native planning and editing procedures: AesFormer's editor follows the plan generated by its thinker, while PhotoFramer generates its own suggestions before editing. Thus, this shared task instruction does not replace their internally generated editing prompts.

\begin{poseprompt}
\small
Preserve the person's identity and the background. Following the intent of the person's existing action, refine the pose to make it more expressive and complete.
\end{poseprompt}

The three general-purpose VLM planners---GPT-6.1-Sol, Qwen3.8-Max, and Gemini-3.8-Flash---receive the same instruction below. Their generated editing instructions vary with the input image and planner and are subsequently passed to Qwen-Image-Edit.

\begin{poseprompt}
\small
Provide editing advice to make the person's pose more fully realized and expressive, while preserving their identity, the background, and the implicit meaning of their existing action. Output only the editing instruction.
\end{poseprompt}

\noindent\textbf{VLM scoring instructions.}
Each scoring request contains the input image followed by the output of a single method, without method names or a ground-truth reference. Outputs from different methods are evaluated in separate requests rather than presented together. All three judges use the same prompt and return independent integer scores from 1 to 5, each accompanied by a one-sentence explanation. The scoring criteria and required response format are~specified~below.

\begin{poseprompt}
\small
\textbf{Pose Improvement (PI).}
Assess whether targeted local refinements make the input pose more complete and expressive while keeping its overall configuration recognizably close to the input. A more appealing replacement pose does not by itself constitute improvement.
\begin{itemize}
    \item \textbf{1:} Substantial deterioration or pose replacement.
    \item \textbf{2:} Some deterioration or excessive departure from the input configuration.
    \item \textbf{3:} Essentially unchanged, with no clear improvement or deterioration.
    \item \textbf{4:} Clear local improvement in completeness or expressiveness.
    \item \textbf{5:} Substantial and appropriate local improvement while remaining close to the input pose.
\end{itemize}

\textbf{Semantic Preservation (SP).}
Assess preservation of the intended action, meaningful gestures, action direction or target, and relevant interactions. Identical keypoint positions are not required.
\begin{itemize}
    \item \textbf{1:} The original action intent is largely lost, or a key interaction is replaced or removed.
    \item \textbf{2:} Clear semantic deviation in a key gesture, action direction or target, or interaction.
    \item \textbf{3:} The broad action category is retained, but important action details or interaction intent change.
    \item \textbf{4:} The core action intent and key interactions are preserved, with minor semantic changes.
    \item \textbf{5:} The original action intent, key gestures, and relevant interactions are fully preserved.
\end{itemize}

\textbf{Action Naturalness (AN).}
Assess the output pose itself for anatomical and biomechanical plausibility, including joint articulation, limb connectivity, wrists and fingers, coordination, and relevant support and contact.
\begin{itemize}
    \item \textbf{1:} Severe anatomical or biomechanical errors.
    \item \textbf{2:} Obvious joint, limb, or contact abnormalities that substantially undermine plausibility.
    \item \textbf{3:} A broadly understandable pose with visible stiffness, poor coordination, or local anatomical issues.
    \item \textbf{4:} A generally natural and coordinated pose with minor local imperfections.
    \item \textbf{5:} Natural and coordinated visible body and hand configurations, with plausible articulation, support, and contact.
\end{itemize}

\textbf{Shared rules.}
Judge the three criteria independently. Ignore improvements in color, sharpness, lighting, or background appearance unrelated to the action. Use visible evidence without inferring hidden anatomy, and do not mistake normal occlusion or foreshortening for anatomical errors. Return only a JSON object with keys \texttt{PI}, \texttt{SP}, and \texttt{AN}, each containing an integer \texttt{score} and a one-sentence \texttt{reason}.
\end{poseprompt}

\noindent\textbf{Pairwise comparison instructions.}
Each request contains three images in order: Input, Candidate A, and Candidate B. The input provides context and is not itself a candidate. The comparison criteria and required response format are~specified~below.

\begin{poseprompt}
\small
Compare Candidate A and Candidate B independently for PI, SP, and AN.

\textbf{PI:}
Prefer beneficial local refinement that improves completeness and expressiveness while retaining the input pose's overall configuration. Substantial pose replacement counts against a candidate. Closeness alone is not improvement, and an unchanged pose should not be preferred over a clearly beneficial refinement merely because it is unchanged.

\textbf{SP:}
Prefer the candidate that better preserves the original intended action, meaningful gestures, and relevant interactions.

\textbf{AN:}
Prefer the candidate with more plausible anatomy, joint and finger configurations, coordination, support, and contact. Evaluate the output pose itself rather than the amount of change.

Judge each criterion independently using visible evidence. Ignore unrelated appearance improvements and do not infer hidden anatomical errors. Select \texttt{tie} when neither candidate has a meaningful advantage, including when both are comparably good or comparably poor.

Return only a JSON object with keys \texttt{PI}, \texttt{SP}, and \texttt{AN}. Each contains a \texttt{preference} of \texttt{A}, \texttt{B}, or \texttt{tie}, and a one-sentence \texttt{reason}. Do not assign numeric scores or select an overall winner.
\end{poseprompt}

\noindent\textbf{Direct SFT comparison.}
Direct SFT receives only the source image and uses the same task instruction reproduced above for AesFormer and PhotoFramer. This fixed instruction is shared by the ordinary and face-aware Direct SFT variants. PoseCue instead receives the source image and predicted pose rendering with its two-image instruction. The Direct SFT comparison uses exactly the same scoring prompt as the main comparison across PoseCue and the seven baselines.

\section{Additional Experiments and Analysis}
\label{sec:supp_ablations}

This section first presents additional qualitative examples,
followed by controlled ablations and quantitative evaluation
on the API benchmark with 5,792 training and 217 test pairs.

NME measures geometric agreement with the aligned peak reference,
while reference-free VLM and human evaluations assess pose improvement,
intent preservation, and action naturalness in the edited images.
Since multiple refinements may reasonably express the same intent,
these evaluations complement single-reference accuracy with
perceptual judgments of the final editing outcome.
NME (\%) normalizes keypoint distances by the square root of the
input-person bounding-box area. Body, Finger, and Overall cover
27 body points (including wrists), 40 finger points (excluding
wrists), and all 67 points, respectively.

\subsection{Additional Qualitative Results}

\begin{figure*}[t]
    \centering
    \includegraphics[width=0.95\textwidth]{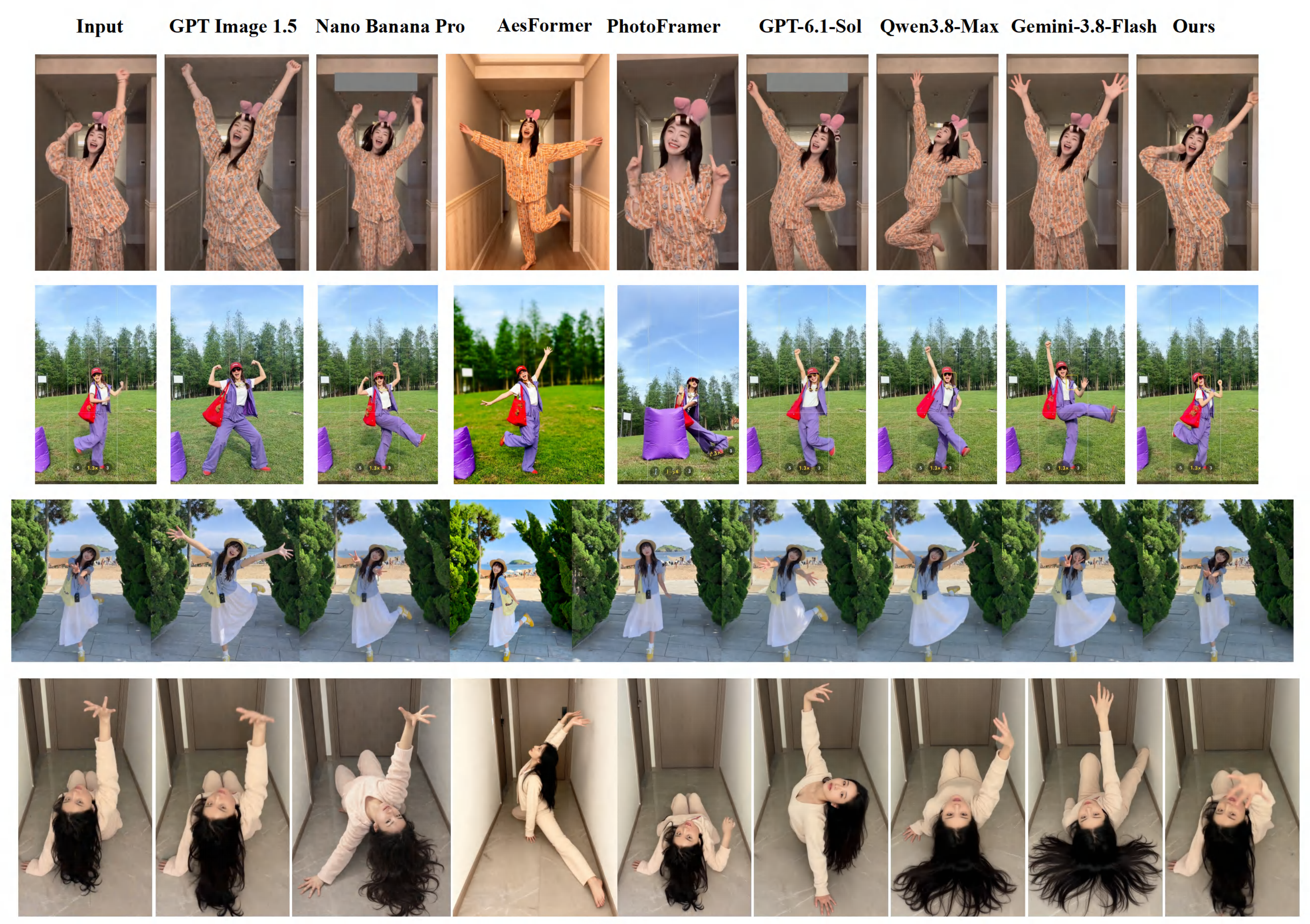}
    \caption{Additional qualitative comparisons with competing methods.
PoseCue refines under-expressed poses toward more complete and
expressive actions while preserving the intent conveyed by the input.}
\label{fig:supp_comparison}
    \vspace{-0.5em}
\end{figure*}

\begin{figure}[t]
    \centering
    \includegraphics[width=\columnwidth]{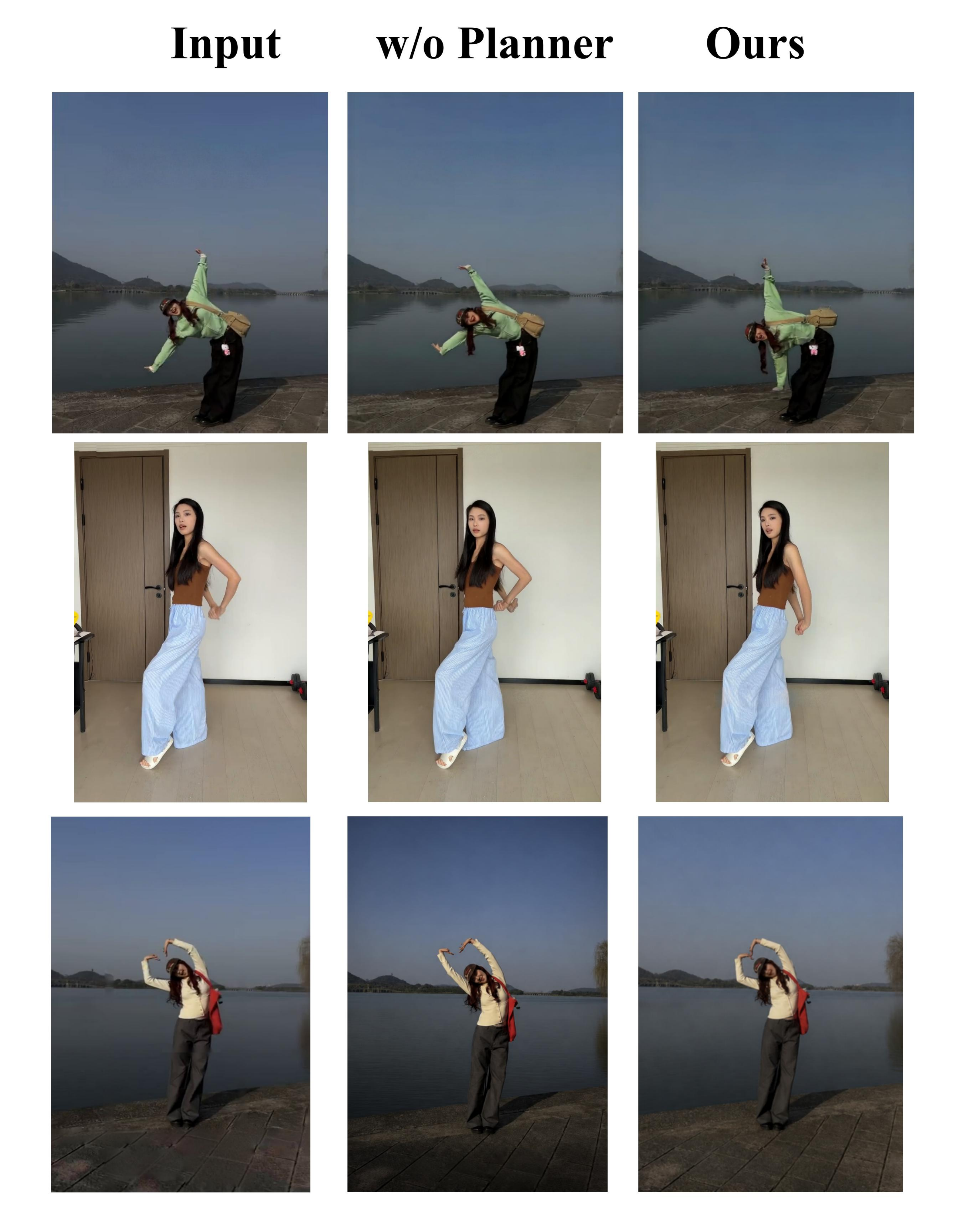}
\caption{Additional qualitative ablation of explicit pose planning.}
    \label{fig:supp_planner}
        \vspace{-0.5em}
\end{figure}

\begin{figure}[t]
    \centering
    \includegraphics[width=\columnwidth]{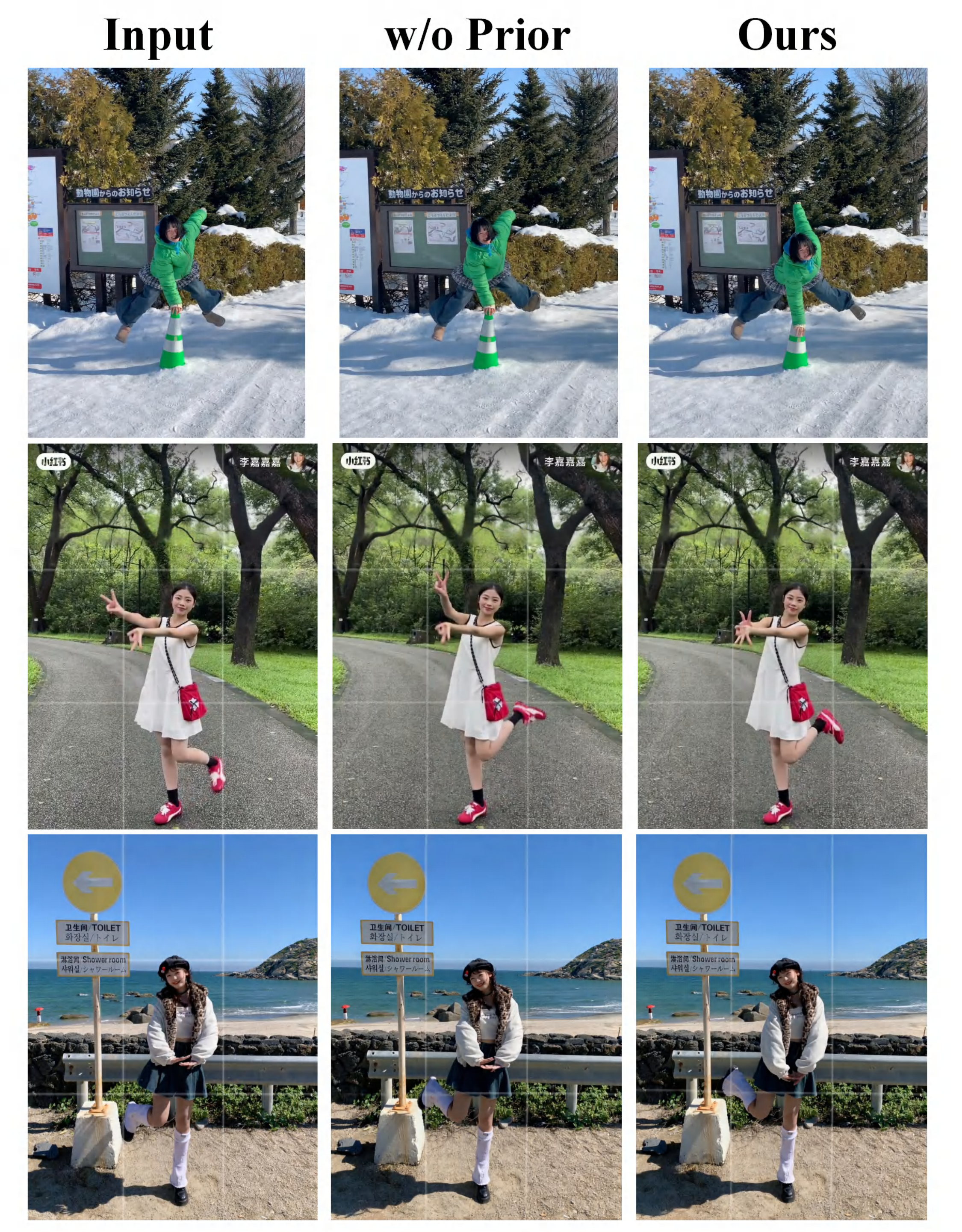}
\caption{Additional qualitative ablation of pose-evolution priors.}
    \label{fig:supp_prior}
        \vspace{-0.5em}
\end{figure}

We extend the qualitative results in the main paper with additional
examples. Figure~\ref{fig:supp_comparison} compares PoseCue with competing
methods, while Figure~\ref{fig:supp_planner} illustrates the effect of explicit pose planning and Figure~\ref{fig:supp_prior} shows the \mbox{effect of pose-evolution priors}.

\subsection{Hierarchical Pose Refinement}
\noindent\textbf{Experimental setup.}
Within each controlled comparison, data, augmentation, optimization,
and training budgets are matched unless explicitly varied.
Following Section~\ref{sec:implementation}, prior-free refiners
train for 100 epochs (batch 16), and predictors for 80 epochs
(batch 32). Encoder comparisons use batch 32, resuming from the
initial frozen-refiner phase's epoch-19 checkpoint and reporting
results at joint-training epoch 109. The complete encoder at this
checkpoint also provides predictor initialization and distillation
targets. At the phase transition, weights are retained while the
optimizer and learning-rate schedule restart.

\begin{table}[t]
\centering
\caption{Effect of hierarchical pose refinement on keypoint prediction.}
\label{tab:supp_hierarchy}
\small
\setlength{\tabcolsep}{4pt}
\begin{tabular}{@{}lccc@{}}
\toprule
Setting & \multicolumn{3}{c}{NME (\%) $\downarrow$} \\
\cmidrule(lr){2-4}
& Body & Finger & Overall \\
\midrule
Single-pass regression
& 4.6062 & 6.8521 & 5.9268 \\
Two-stage refinement
& 4.5886 & 6.3668 & 5.6577 \\
\textbf{Hierarchical refinement (Ours)}
& \textbf{4.3908} & \textbf{6.1122} & \textbf{5.4312} \\
\bottomrule
\end{tabular}
\end{table}
\begin{table}[t]
\centering
\caption{Effect of intermediate peak supervision with the same hierarchical refiner and loss terms.}
\label{tab:supp_supervision}
\small
\setlength{\tabcolsep}{4pt}
\begin{tabular}{@{}lccc@{}}
\toprule
Setting & \multicolumn{3}{c}{NME (\%) $\downarrow$} \\
\cmidrule(lr){2-4}
& Body & Finger & Overall \\
\midrule
All terms at final output
& 4.3887 & 6.1629 & 5.4685 \\
\textbf{All-stage Supervision (Ours)}
& \textbf{4.0771} & \textbf{5.9873} & \textbf{5.1671} \\
\bottomrule
\end{tabular}
\end{table}
\begin{table*}[t]
\centering
\caption{Effect of pose-evolution prior supervision with fixed single-image architecture and temporal initialization.}
\label{tab:supp_distillation}
\small
\setlength{\tabcolsep}{4pt}
\begin{tabular}{lccccccc}
\toprule
Setting & \multicolumn{4}{c}{Training objective}
& \multicolumn{3}{c}{NME (\%) $\downarrow$} \\
\cmidrule(lr){2-5}\cmidrule(lr){6-8}
& $\mathcal{L}_{\mathrm{peak}}$
& $\mathcal{L}_{\mathrm{feat}}$
& $\mathcal{L}_{\mathrm{resp}}$
& $\mathcal{L}_{\mathrm{mid}}$
& Body & Finger & Overall \\
\midrule
Peak supervision only
& $\checkmark$ & -- & -- & --
& 2.8243 & 4.3376 & 3.7129 \\
+ prior representation alignment
& $\checkmark$ & $\checkmark$ & -- & --
& 2.4561 & 3.8747 & 3.2658 \\
+ injection response alignment
& $\checkmark$ & $\checkmark$ & $\checkmark$ & --
& 2.3616 & 3.8049 & 3.1762 \\
\textbf{Ours}
& $\boldsymbol{\checkmark}$ & $\boldsymbol{\checkmark}$
& $\boldsymbol{\checkmark}$ & $\boldsymbol{\checkmark}$
& \textbf{2.3488} & \textbf{3.7277} & \textbf{3.1176} \\
\bottomrule
\end{tabular}
\end{table*}
\begin{table}[t]
\centering
\caption{Effect of temporal and skeletal-neighbor attention on teacher-conditioned pose refinement.}
\label{tab:supp_temporal_organization}
\scriptsize
\setlength{\tabcolsep}{2pt}
\begin{tabular}{@{}lccccc@{}}
\toprule
Setting
& \shortstack{Temporal\\attention}
& \shortstack{Skeletal-neighbor\\attention}
& \multicolumn{3}{c}{NME (\%) $\downarrow$} \\
\cmidrule(lr){4-6}
& & & Body & Finger & Overall \\
\midrule
\shortstack[l]{w/o temporal\\attention}
& -- & $\checkmark$
& 2.5207 & 3.8756 & 3.3226 \\[3pt]
\shortstack[l]{w/o skeletal-neighbor\\attention}
& $\checkmark$ & --
& 2.3825 & 3.8203 & 3.2151 \\[3pt]
\shortstack[l]{\textbf{Complete encoder}\\\textbf{(Ours)}}
& $\boldsymbol{\checkmark}$ & $\boldsymbol{\checkmark}$
& \textbf{2.3278} & \textbf{3.6379} & \textbf{3.0603} \\
\bottomrule
\end{tabular}
\end{table}
\noindent\textbf{Hierarchical Pose Refinement.}
To evaluate the coarse-to-fine design, Table~\ref{tab:supp_hierarchy}
compares single-pass joint regression of all 67 points, body--finger
refinement, and complete body--whole-hand--finger refinement. The latter two retain
wrist displacement propagation; only the complete hierarchy adds explicit
whole-hand translation and rotation. All variants train from untrained
initializations for 100 epochs without priors, with a trainable visual
backbone and final-output supervision only:
\[
\mathcal{L}_{70/30}(Y)
=0.7\,\mathrm{NME}_{\mathrm{Body27}}(Y)
+0.3\,\mathrm{NME}_{\mathrm{Finger40}}(Y).
\]
The two errors are computed separately before weighting.
Hierarchical refinement improves pose prediction accuracy over both single-pass and two-stage alternatives.

\noindent\textbf{Peak Supervision of Intermediate Outputs.}
Table~\ref{tab:supp_supervision} tests supervision location in the complete
no-prior hierarchy under the same 100-epoch protocol, keeping
\[
\mathcal{L}
=0.2\mathcal{L}_{\mathrm{body}}
+0.8\mathcal{L}_{\mathrm{stage2}}
+0.1\mathcal{L}_{\mathrm{candidate}}
+0.1\mathcal{L}_{\mathrm{final}}.
\]
The complete setting supervises the body-stage output, whole-hand-stage
output, ungated finger candidate, and final pose. The alternative redirects
all three intermediate terms to final coordinates, retaining the same
architecture and loss terms. \emph{Ungated fingers} denotes the 40 finger coordinates
before correction gating; the final pose contains all 67 points after
gating and refinement. Body and candidate terms supervise their respective
point sets; stage2 and final terms use \(\mathcal{L}_{70/30}\).
All four losses remain active, with unchanged coefficients,
point sets, validity rules, candidate eligibility, and normalization.
Supervising intermediate outputs improves the hierarchical refiner’s pose prediction accuracy.

\noindent\textbf{Anatomical Relationships in Pose Refinement.}
\begin{table}[t]
\centering
\caption{Effect of anatomical relation mechanisms in the hierarchical pose refiner without priors.}
\label{tab:supp_relations}
\scriptsize
\setlength{\tabcolsep}{2pt}
\begin{tabular}{@{}lccccc@{}}
\toprule
Setting
& \shortstack{Relation\\encoding}
& \shortstack{Parent--child\\correction}
& \multicolumn{3}{c}{NME (\%) $\downarrow$} \\
\cmidrule(lr){4-6}
& & & Body & Finger & Overall \\
\midrule
\shortstack[l]{w/o relation\\encoding}
& -- & $\checkmark$
& 4.5083 & 6.2749 & 5.6127 \\[3pt]
\shortstack[l]{w/o parent--child\\correction}
& $\checkmark$ & --
& 4.5836 & 6.4215 & 5.6874 \\[3pt]
\shortstack[l]{\textbf{Complete refiner}\\\textbf{(Ours)}}
& $\boldsymbol{\checkmark}$ & $\boldsymbol{\checkmark}$
& \textbf{4.3908} & \textbf{6.1122} & \textbf{5.4312} \\
\bottomrule
\end{tabular}
\end{table}
Table~\ref{tab:supp_relations} evaluates relation encoding and parent--child
displacement correction by comparing the
complete no-prior refiner with two variants, each disabling one mechanism. Removing correction includes its wrist
fusion contribution but retains feature propagation, wrist-driven hand
displacement, and subsequent refinement. All three settings share initial
weights and use 100 epochs with final-only \(\mathcal{L}_{70/30}\).
The complete refiner is the same final-only hierarchical baseline used in
Table~\ref{tab:supp_hierarchy}. Both relation encoding and parent--child correction contribute to
more accurate pose refinement.

\subsection{Pose-Evolution Prior Learning and Distillation}

\noindent\textbf{Effect of Pose-Evolution Prior Distillation.}
Table~\ref{tab:supp_distillation} evaluates distillation with the same
single-image architecture \(\mathcal{R}+\mathcal{P}+\mathcal{A}_{\mathrm{img}}\),
complete temporal initialization, and predictor protocol.
All four settings use the encoder's joint-training
epoch-109 checkpoint. In all four settings, \(\mathcal{L}_{\mathrm{peak}}\)
uses the all-stage supervision of Table~\ref{tab:supp_supervision}, with
body, whole-hand-stage, ungated-finger, and final-output weights of
0.2, 0.8, 0.1, and 0.1, respectively, without renormalization.
\emph{Peak supervision only} retains this full keypoint supervision and
temporal initialization but disables every distillation loss. The remaining settings
cumulatively add prior representation alignment
\(\mathcal{L}_{\mathrm{feat}}\), adapter response alignment
\(\mathcal{L}_{\mathrm{resp}}\), and intermediate prior readout alignment
\(\mathcal{L}_{\mathrm{mid}}\), using the same fixed encoder.
The retained distillation terms use the coefficients specified
in Section~\ref{sec:implementation}, without renormalization.
Prior representation alignment substantially improves pose refinement,
while response and intermediate-readout alignment provide smaller
additional gains.

\noindent\textbf{Attention Branches for Pose-Evolution Prior Learning.}
Table~\ref{tab:supp_temporal_organization} evaluates the two parallel
attention branches. We compare the complete temporal encoder
with variants disabling either same-part temporal attention or
skeletal-neighbor attention across observations. Each variant suppresses
only the selected branch's output residual throughout training and
evaluation, including both subpaths and reconstruction encoding.
Both temporal and skeletal-neighbor attention improve the encoder's
ability to exploit path information for pose refinement.

\subsection{Pose-Guided Image Editing}
\begin{table}[t]
\centering
\caption{Effect of explicit pose planning and Face-Aware Fine-Tuning on image-level scores.}
\label{tab:supp_planner}
\footnotesize
\setlength{\tabcolsep}{2pt}
\begin{tabular}{@{}lccc@{}}
\toprule
Setting & \multicolumn{3}{c}{Mean VLM score $\uparrow$} \\
\cmidrule(lr){2-4}
& PI & SP & AN \\
\midrule
w/o Planner
& 3.193 & 3.984 & 4.205 \\
w/o Planner + Face-aware FT
& 3.171 & 3.995 & 4.228 \\
\textbf{PoseCue (Ours)}
& \textbf{3.372} & \textbf{4.471} & \textbf{4.252} \\
\bottomrule
\end{tabular}
\end{table}

Tables~\ref{tab:supp_planner}
and~\ref{tab:supp_prior_downstream} report PI, SP, and AN following the main paper's
five-point evaluation, averaged over test samples and GPT-6.1 Sol,
Claude Sonnet 5.5, and Gemini 3.8 Flash.

\noindent\textbf{Effect of Explicit Pose Planning.}
Table~\ref{tab:supp_planner} compares three Qwen-Image-Edit-2511
configurations fine-tuned on the same pairs: ordinary Direct SFT
(\emph{w/o Planner}), Direct SFT with Face-Aware Fine-Tuning, and PoseCue.
The first two use generic refinement instructions and differ only in
flow-matching loss weighting, with matched initialization, optimization,
and budget.
Relative to Direct SFT, PoseCue's gains in pose improvement and intent
preservation primarily arise from explicit planning, while Face-Aware
Fine-Tuning targets facial identity preservation.

\noindent\textbf{Downstream Benefits of Pose-Evolution Priors.}
\begin{table}[t]
\centering
\caption{Effect of pose-evolution priors on image-level scores using the same face-aware fine-tuned editor.}
\label{tab:supp_prior_downstream}
\small
\setlength{\tabcolsep}{4pt}
\begin{tabular}{@{}lccc@{}}
\toprule
Setting & \multicolumn{3}{c}{Mean VLM score $\uparrow$} \\
\cmidrule(lr){2-4}
& PI & SP & AN \\
\midrule
w/o Prior + Face-aware FT
& 2.928 & 4.267 & 4.217 \\
\textbf{PoseCue (Ours)}
& \textbf{3.372} & \textbf{4.471} & \textbf{4.252} \\
\bottomrule
\end{tabular}
\end{table}
Table~\ref{tab:supp_prior_downstream} tests whether pose-evolution priors
improve edited images through PI, SP, and AN.
\emph{w/o Prior + Face-aware FT} uses the all-stage-supervised, prior-free
refiner in Table~\ref{tab:supp_supervision}, corresponding to \emph{w/o prior}
in the main paper. PoseCue uses the
complete single-image prior-guided planner. Both settings retain skeleton
conditioning and share the same frozen, face-aware fine-tuned
Qwen-Image-Edit-2511 editor, input portraits, rendering procedure, prompts,
and matched sampling settings. The comparison therefore evaluates the
prior's downstream contribution under a fixed editor.
Under the same peak supervision and a shared editor, the prior-free
planner's higher NME accompanies weaker perceived pose improvement
and intent preservation, consistent with ineffective or semantically
misdirected refinements.

\noindent\textbf{Skeleton Adherence.}
\begin{table}[t]
\centering
\caption{Skeleton adherence of the image editor used in PoseCue.}
\label{tab:supp_adherence}
\small
\setlength{\tabcolsep}{4pt}
\begin{tabular}{lccc}
\toprule
Setting
& \multicolumn{3}{c}{
  \shortstack{Output-to-condition\\NME (\%) $\downarrow$}
} \\
\cmidrule(lr){2-4}
& Body & Finger & Overall \\
\midrule
\textbf{PoseCue (Ours)} &1.6427 &2.1670 &1.9435 \\
\bottomrule
\end{tabular}
\end{table}
Table~\ref{tab:supp_adherence} evaluates how faithfully the
downstream image editor executes the upstream pose refinement
plan, reusing the same generated images.
We compute Body, Finger, and Overall NME between re-detected
output keypoints and the supplied skeleton, rather than the
peak reference. Both poses are mapped to the same source-image
coordinate system and normalized by the input-person bounding box.
We use a fixed Sapiens2-1B Goliath-308 detector and select the
same predefined 67 keypoints used by the planner:
27 body keypoints (including wrists) and 40 finger keypoints
(excluding wrists). Only output keypoints with confidence
not less than 0.5 and valid corresponding skeleton points
are included.
The low NME suggests that the editor closely follows the
planned pose, while the measured discrepancy may also
reflect pose-estimation~and~coordinate-alignment~errors.

\section{Data Use, Ethics, and Release}
\label{sec:data_use}

\noindent\textbf{Data sources and permissions.}
The benchmark uses videos from Xiaohongshu, Douyin, and YouTube. We obtained the relevant permissions for research use and reproduction of the examples shown in the paper, together with consent from the depicted individuals. Data use and redistribution are limited by these permissions and applicable platform terms.

\noindent\textbf{Privacy and data handling.}
Access to source images and associated records is restricted to authorized research personnel, and identifying metadata is limited to what is necessary for data management. Images processed by external APIs are handled in accordance with the obtained permissions and applicable service terms.

\noindent\textbf{Human evaluation and ethical oversight.}
Evaluation participants received information about the study purpose, tasks, and use of their responses and provided informed consent. Participation was voluntary, with the option to withdraw. Participant records are handled confidentially, and evaluation results are reported in aggregate.

\noindent\textbf{Release scope and access.}
We will make the released data, benchmark
construction scripts, and code available by the camera-ready deadline. Only materials covered by the relevant permissions will be distributed. We provide a mechanism for depicted individuals and rights holders to~request~removal.

\noindent\textbf{Intended use and misuse considerations.}
PoseCue is intended for research on pose improvement and authorized portrait editing. Altering a person's pose could misrepresent their actions or interactions and enable deceptive or non-consensual content. Our usage guidance emphasizes subject consent, clear identification of edited outputs, and avoidance of impersonation, harassment, or other harmful uses. Generated results should not be presented as unaltered records of a person's behavior.

\end{document}